\PassOptionsToPackage{table}{xcolor}
\documentclass{article}
\usepackage{iclr2026_conference,times}
\usepackage{iftex}
\ifXeTeX
  \usepackage{fontspec}
\fi
\usepackage{float}

\usepackage{longtable}
\usepackage{needspace}
\usepackage{booktabs}
\usepackage[table]{xcolor}
\usepackage{array}
\usepackage{caption}
\usepackage{amsmath,amsfonts,bm}
\usepackage{booktabs}
\usepackage{graphicx}

\def\eqref#1{equation~\ref{#1}}

\def\1{\bm{1}}

\DeclareMathAlphabet{\mathsfit}{\encodingdefault}{\sfdefault}{m}{sl}
\SetMathAlphabet{\mathsfit}{bold}{\encodingdefault}{\sfdefault}{bx}{n}

\usepackage{hyperref}
\usepackage{url}

\usepackage{tabularx}
\usepackage{xspace}

\newcommand{\ourmethod}{BiomedEureka\xspace}
\definecolor{effectcolor}{HTML}{C0712F}
\definecolor{evidencecolor}{HTML}{4A7AB5}
\usepackage[skins,breakable]{tcolorbox}
\definecolor{bxblue}{HTML}{3B82F6}
\definecolor{bxblueBG}{HTML}{EFF6FF}
\definecolor{bxnavy}{HTML}{1E40AF}
\definecolor{bxslate}{HTML}{64748B}
\definecolor{bxslateBG}{HTML}{F8FAFC}
\definecolor{bxamber}{HTML}{D97706}
\definecolor{bxamberBG}{HTML}{FFFBEB}
\definecolor{tablegroup}{HTML}{EFF6FF}
\newtcolorbox{promptbox}[1]{enhanced,breakable,colback=bxblueBG,colframe=bxblue,
  colbacktitle=bxblue,coltitle=white,title={#1},fonttitle=\bfseries\small,
  boxrule=0.6pt,arc=2mm,left=5pt,right=5pt,top=3pt,bottom=3pt,toptitle=2pt,bottomtitle=2pt}
\newtcolorbox{turnbox}[3]{enhanced,breakable,colback=#1,colframe=#2,
  colbacktitle=#2,coltitle=white,title={#3},fonttitle=\bfseries\scriptsize,
  boxrule=0.5pt,arc=1.5mm,left=5pt,right=5pt,top=2pt,bottom=2pt,toptitle=1pt,bottomtitle=1pt,
  before skip=4pt,after skip=4pt}
\newtcolorbox{toolbox}[1]{enhanced,breakable,colback=white,colframe=bxblue,
  colbacktitle=bxblue,coltitle=white,title={#1},fonttitle=\bfseries\scriptsize,
  colbacklower=bxslateBG,segmentation style={draw=bxblue,dashed},
  boxrule=0.9pt,arc=1.5mm,left=5pt,right=5pt,top=2pt,bottom=2pt,toptitle=1pt,bottomtitle=1pt,
  before skip=4pt,after skip=4pt}

\title{ \vspace{-1.5em} \ourmethod: turning real-world patient journeys into a self-improving biomedical discovery engine}

\author{\mbox{Alejandro Lozano$^{1,2,*,\dagger}$},
\mbox{Jeya Maria Jose Valanarasu$^{1,*}$},
\mbox{Peniel Argaw$^{1,*}$},\\
\mbox{Timothy Ossowski$^{1}$},
\mbox{Cliff Wong$^{1}$},
\mbox{Naoto Usuyama$^{1}$},
\mbox{Maximilian Rokuss$^{1,3}$},
\mbox{Ryan D'Cunha$^{2}$},\\
\mbox{Akira Nishii$^{2}$},
\mbox{Brian Piening$^{4,5}$},
\mbox{Tristan Naumann$^{1}$},
\mbox{Serena Yeung-Levy$^{2,\ddag}$},
\mbox{Carlo Bifulco$^{4,5,\ddag}$},
\mbox{Hoifung Poon$^{6,\ddag}$} \\
[0.6em]
\mbox{$^{1}$Microsoft Research}
\quad\mbox{$^{2}$Stanford University}
\quad\mbox{$^{3}$Heidelberg University}
\quad\mbox{$^{4}$Providence Genomics} \\
\mbox{$^{5}$Earle A. Chiles Research Institute, Providence Cancer Institute}
\quad\mbox{$^{6}$Recursion}
}

\iclrpreprint
\begin{document}

\maketitle
{\renewcommand{\thefootnote}{}\footnotetext{
*Equal contribution,$^{\dagger}$Research conducted as part of an internship at Microsoft , $\ddag$Corresponding authors. Emails: Serena Yeung-Levy: \url{syyeung@stanford.edu}, Carlo Bifulco: \url{carlo.bifulco@providence.org}, Hoifung Poon: \url{hoifung.poon@recursion.com}}

}

\vspace{-2.2em}
\begin{figure}[H]
    \centering
    \includegraphics[width=1\linewidth]{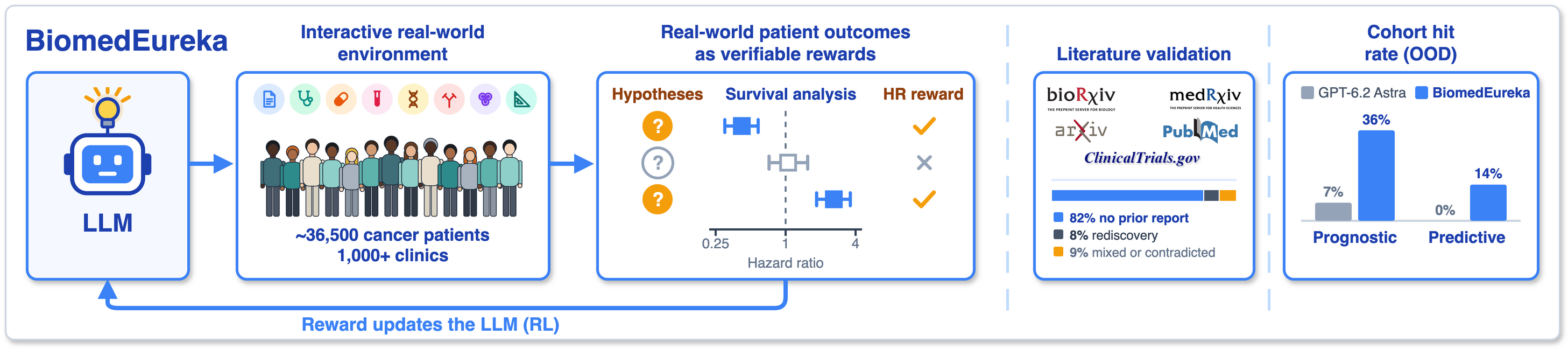}
    \caption*{\textbf{Unlocking biomedical discovery from real-world patient data.} \ourmethod converts multimodal patient data into interactive reinforcement learning environments in which clinical outcomes provide verifiable feedback. LLMs interact with these environments to discovery  novel biomarker–outcome associations that stratify patients into groups with distinct survival outcomes without expert guidance. \ourmethod discovers more than twice as many  associations as frontier models like GPT-6.2 Astra. Of the statistically significant associations discovered, 82\% have no prior report in a literature search spanning more than 332 million scientific documents.}
    \label{fig:main}
\end{figure}

\vspace{-1.5em}
\begin{abstract}

 Human biology is characterized by immense complexity and heterogeneity giving rise to a vast landscape of biological mechanisms, disease manifestations, and therapeutic responses. While laboratory experiments, observational studies, and clinical trials have been central to advancing biomedical discovery, they only explore a small fraction of this vast biomedical landscape. Real-world patient journeys offer a readily available population-scale data source to help accelerate biomedical discovery. However, distilling actionable insights from multimodal, longitudinal data is extremely challenging. This is due to the hypothesis space having a plethora of discrete and numeric features giving rise to virtually limitless combinations.

In this paper, we present \ourmethod, a self-improving agentic AI framework that aims to turn population-scale real-world patient data from passive observations to an active discovery engine. The key idea is to leverage real-world clinical outcomes as verifiable rewards in reinforcement learning, enabling a large language model (LLM) to efficiently explore the exponentially large hypothesis space and discover clinically meaningful patients subgroups and candidate mechanisms of action.
To evaluate the efficacy of \ourmethod, we conducted a case study on oncology at Providence, a large health system with 51 hospitals and over 1,000 clinics across seven U.S. states, constructing 51 cancer type–treatment cohorts from more than 36,000 patients spanning 8 cancer types and 29 drugs. \ourmethod explored multimodal patient data, including clinical records, laboratory values, tumor genomic sequencing, immunohistochemistry, HLA typing, and tumor-microenvironment features derived from H\&E pathology slides, to identify statistically supported associations that stratify patients by survival outcomes.

Initialized with a standard 27B-parameter open-weight language model, \ourmethod uses self-improving reinforcement learning to discover more than twice as many such associations as frontier models like GPT-6.2 Astra. A literature search of more than 332 million scientific documents found no prior report for 82\% of \ourmethod's statistically supported associations. These include a \emph{TP53}/PD-L1-defined subgroup associated with longer survival on nab-paclitaxel compared to solvent-based paclitaxel in lung cancer; a previously unrecognized \emph{SMAD4}--\emph{TCF7L2} prognostic interaction in colorectal cancer that was not apparent from either marker alone; and a three-biomarker combination of low tumor mutational burden and absence of \emph{FGF3} and \emph{RECQL4} alterations associated with longer survival on ribociclib in breast cancer.

\ourmethod's open-weight foundation also enables deployment entirely within a health system’s infrastructure, ensuring patient data remain within the institution.

\end{abstract}

\section{Introduction}
\vspace{-1em}

Medicine has become increasingly data-rich, generating zettabytes of data worldwide. As a patient navigates the healthcare system, electronic health records (EHRs) capture longitudinal observations of a patient's journey through laboratory measurements, vital signs, diagnoses, medications, treatments, and clinical outcomes. Clinical notes and reports further enrich these records by capturing nuanced clinical findings and disease progression which  are often not represented in structured data \citep{wong2025universal, jee2024}. Beyond routine clinical records, advances in molecular profiling—including gene panels, pathology, tumor sequencing, and immunohistochemistry—provide increasingly detailed insights into disease biology and its underlying mechanisms.\citep{saltz2018spatial,kather2019deep,fu2020pan,xu2024whole,chen2024general,vorontsov2024foundation}. Large-scale linkage of these modalities to treatment outcomes is no longer hypothetical: clinicogenomic databases assembled from routine care already support outcome analyses across tens of thousands of patients and hundreds of unique observations \citep{singal2019association,valanarasu2026multimodal, jee2024}. Yet this abundance of data presents a paradox: while richer clinical and molecular measurements create unprecedented opportunities for discovery, they also make it increasingly difficult to identify relationships that are biologically meaningful and clinically relevant.

\begin{figure}[t]
\vspace{-3em}
    \centering
        \includegraphics[
        width=\linewidth,
        trim=0 0.3cm 0 0,
        clip
    ]{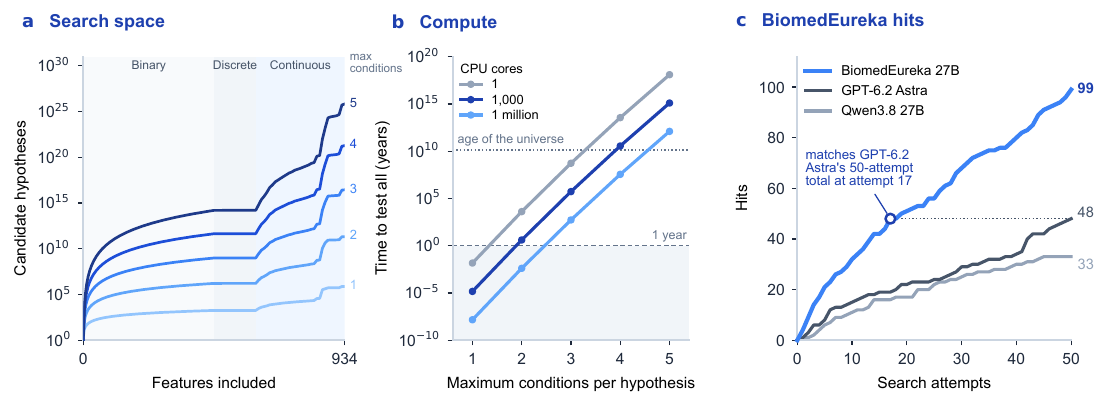}
    \caption{\textbf{Learning to discover in an intractable biomedical hypothesis space.}
(a) Candidate hypotheses in a sample Providence patient cohort as its 934 features are added, binary first, then discrete, then continuous, for hypotheses with at most one to five conditions.
Integrating data from additional health systems could further
expand this already intractable search space.
(b) Time needed to test every candidate in our cohorts with a prognostic and a predictive test, on 1, 1,000 and 1 million CPU cores.
(c) Rather than searching exhaustively, \ourmethod learns
to prioritize promising hypotheses through
reinforcement learning, identifying
statistically supported associations (hits) within a limited search
budget. \ourmethod identifies more than twice as many hits as GPT-6.2 Astra across our discovery cohorts.}
    \label{fig:search-space}
\end{figure}

Despite this challenge, large-scale real-world cohorts offer an unprecedented opportunity to advance precision medicine by addressing a fundamental question: \emph{which clinical and molecular characteristics are informative of future clinical outcomes?} In oncology, for example, heterogeneity in patient outcomes may be associated with clinical state, molecular alterations, and tumor microenvironment properties \citep{binnewies2018understanding,bruni2020immune}. Understanding these relationships could enable the identification of subpopulations with distinct prognoses, including patients who experience unusually favorable outcomes within cohorts characterized by generally poor prognoses. Thus, characterizing the molecular and clinical features that distinguish these patients could reveal previously unrecognized prognostic associations, identify novel biomarkers, and reveal new avenues for therapeutic investigation. However, as more clinical and molecular features are considered jointly, the number of possible hypotheses grows combinatorially, making the systematic identification of such relationships increasingly challenging. In our experiments with data from a single healthcare provider system, we curated up to 934 patient features per cohort. Because continuous features such as laboratory values and tissue markers can be split at many thresholds, even short hypotheses are numerous: in the largest cohort, hypotheses with at most three conditions number about $3\times10^{16}$, and those with at most five about $7\times10^{25}$ (Figure~\ref{fig:search-space}a). Testing every candidate against patient outcomes quickly becomes infeasible: across our 51 cohorts, with a prognostic and a predictive test for each hypothesis, 1,000 CPU cores would need about 4 years for hypotheses with up to two conditions, 500,000 years for up to three, and longer than the age of the universe for up to four. Each additional condition multiplies this time by more than 30,000, so more hardware barely helps: even a million cores would need about 500 years for up to three conditions (Figure~\ref{fig:search-space}b).

Navigating this enormous search space requires more than computational power: it requires a strategy for prioritizing hypotheses using existing biomedical knowledge while remaining open to unexpected relationships. Large language models (LLMs) offer a promising foundation for such knowledge-guided exploration. Recent LLM-based co-scientists have demonstrated the ability to generate and prioritize hypotheses, design experiments, and autonomously interact with scientific tools \citep{lozano2023clinfo,lu2024scientist,boiko2023autonomous,gottweis2025accelerating,burgess2026papersearchqa}. However, existing systems predominantly rely on scientific knowledge encoded in text, often retrieved and synthesized from scientific literature, and evaluate hypotheses based on plausibility, expert preference, or agreement with established findings \citep{si2024can,zhou2024hypothesis,majumder2024discoverybench}. Although this knowledge can guide exploration toward biologically feasible relationships, it may also bias discovery toward what is already known overlooking unexpected associations which could be clinically meaningful but have not been established yet.

\begin{figure}[!tp]
    \centering
    \vspace{-4em}\includegraphics[width=0.95\linewidth]{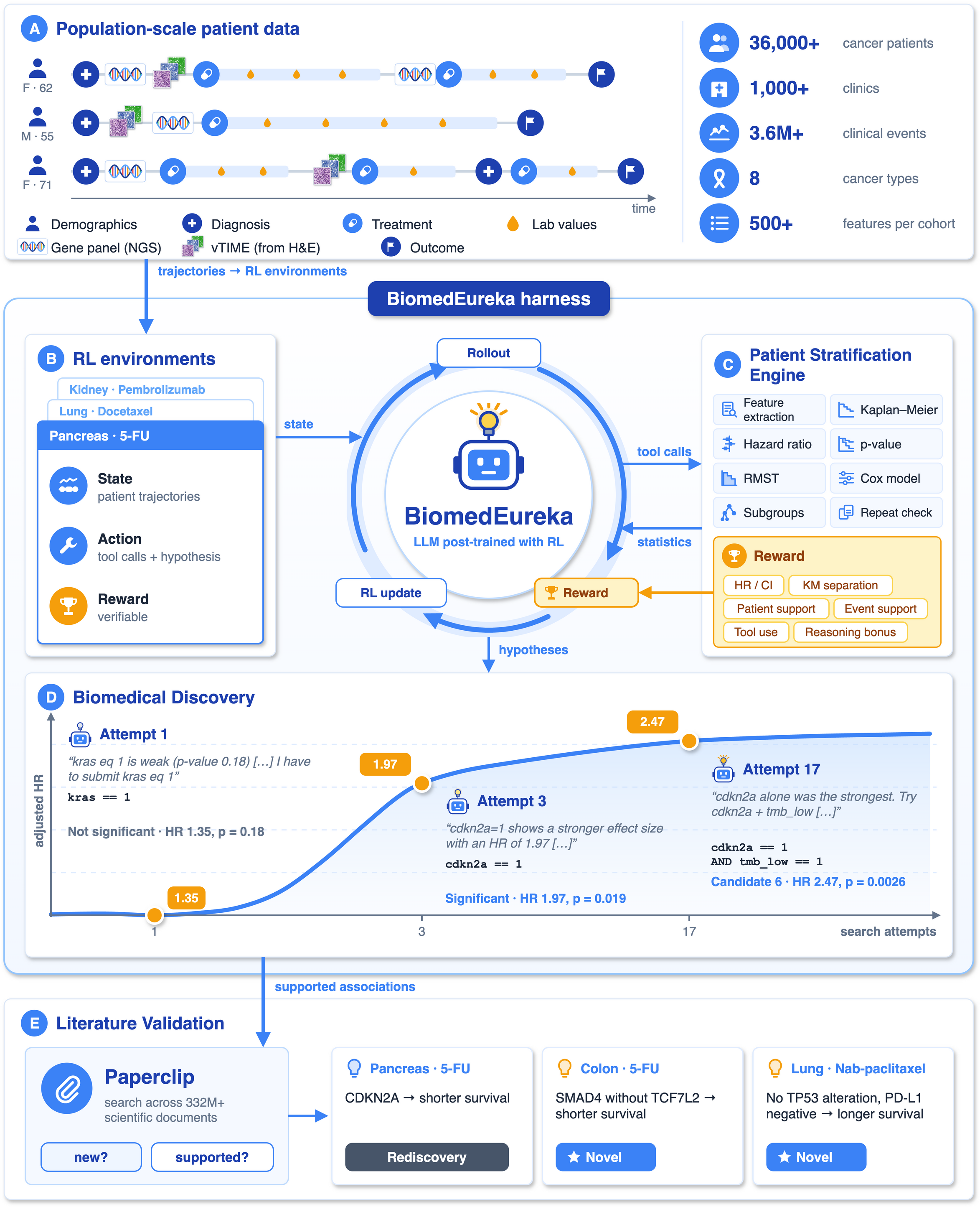}
    \caption{\textbf{Overview of \ourmethod.} \textbf{(A)} Population-scale real-world data: longitudinal patient journeys combining EHR, laboratory values, gene panels (NGS), and virtual tumor immune microenvironment (vTIME) features inferred from H\&E slides.  \textbf{(B)} The data are organized into cancer type–treatment cohort environments, where the LLM interacts with each environment through tool calls to formulate hypotheses. Each hypothesis receives a verifiable reward, which is then used to update the LLM through reinforcement learning. \textbf{(C)} The patient stratification engine tests each hypothesis against observed survival and returns reward terms. \textbf{(D)} An example of test-time discovery in the pancreatic cancer, 5-FU cohort: building on earlier attempts, \ourmethod moves from a non-significant marker (\emph{KRAS}, attempt 1) to a significant one (\emph{CDKN2A}, attempt 3) to Candidate 6 (\emph{CDKN2A} with low TMB, attempt 17). Quotes are excerpts of the model's reasoning; HRs are those returned by the cohort tool. \textbf{(E)} Statistically supported associations are checked against more than 332 million scientific documents using Paperclip.}
    \label{fig:overview}
\end{figure}

Overcoming these limitations requires grounding hypothesis generation in empirical evidence rather than relying solely on existing scientific literature. Real-world clinical data offers a compelling opportunity to generate real-world evidence by systematically exploring relationships between clinical and molecular characteristics, treatment exposures, and patient outcomes. Across health systems, millions of such observations accumulate, capturing diverse molecular profiles, treatment sequences, and clinical trajectories that are difficult to study prospectively. Collectively, these observations provide a rich empirical foundation for discovering previously unrecognized prognostic associations, identifying clinically meaningful patient subpopulations, and generating hypotheses about potential treatment effects, with patient survival serving as a measurable feedback signal to guide the discovery process.

Reinforcement learning has substantially advanced LLM reasoning in domains where proposed solutions can be evaluated automatically \citep{shao2024deepseekmath,guo2025deepseek}. Scientific discovery has largely lacked this advantage: the validity of a novel hypothesis is typically unknown at the time it is proposed. Real-world clinical data offer a distinctive exception. A hypothesis defining a molecularly or clinically characterized patient subgroup can be evaluated directly against observed patient outcomes, providing a measurable signal of its statistical support. By using this signal as a reward, models can learn to discover associations beyond those described in their pretraining literature (Figure~\ref{fig:search-trajectory}), identifying previously unrecognized interactions among biomarkers, treatments, and patient characteristics. Crucially, this enables models to learn generalizable strategies for biomedical discovery that can subsequently be applied to new patient populations and contexts. Rather than relying solely on biomedical knowledge acquired during pretraining, models can learn from outcome-grounded feedback how to formulate more promising hypotheses, and then apply these learned strategies to search previously unseen clinical cohorts \citep{romeraparedes2024mathematical,hubert2026olympiad,yuksekgonul2026learning}.

We operationalize this idea through \ourmethod, an LLM-based biomedical discovery engine that learns to generate and evaluate scientific hypotheses through reinforcement learning on population-scale clinical data (Figure~\ref{fig:overview}). We construct 51 cancer type--treatment cohort environments (37 for reinforcement learning and 14 held out for evaluation) from a real-world oncology dataset comprising 36,542 patients across more than 1,000 clinical sites, spanning 8 cancer types and 29 unique drugs. Within each environment, the model combines prior biomedical knowledge with experience gained through reinforcement learning to formulate hypotheses as combinations of clinical, genomic, and tissue characteristics defining patient subgroups, and evaluates their associations with survival outcomes using adjusted Cox proportional hazards models. We develop a verifiable reward that integrates effect size and statistical significance, together with auxiliary signals for valid tool use, subgroup balance, survival curve separation, and treatment specificity. Through Group Relative Policy Optimization (GRPO), \ourmethod learns to discover hypotheses in the combinatorial space of biomedical hypotheses using direct feedback from patient outcomes, without requiring expert annotations or LLM-based judges.

Our contributions are threefold
\begin{enumerate}
   \item \textbf{An interactive discovery harness and outcome-grounded reinforcement learning for biomedical discovery.}
We introduce an agentic framework that turns real-world clinical cohorts into interactive environments equipped with statistical stratification and survival-modeling tools enabling LLMs to propose, test, and refine hypotheses. Using observed patient survival as a verifiable reward, reinforcement learning further improves the model's discovery capabilities without expert supervision.

    \item \textbf{Scaling biomedical discovery with real-world clinical data.}
       We train \ourmethod-27B on clinical data from a large healthcare provider system. Compared with the frontier model GPT-6.2 Astra, it finds more than twice as many statistically supported prognostic associations and more than twice as many predictive associations (Figure~\ref{fig:search-space}c). The advantage also holds on cancer type--drug cohorts never seen during training.

    \item \textbf{Potentially novel, clinically relevant candidate biomarkers across cancers.}
    We identify more than 100 statistically supported associations, including candidate biomarkers such as a \emph{TP53}/PD-L1-defined subgroup associated with favorable survival on nab-paclitaxel but not solvent-based paclitaxel in lung cancer, where no established biomarker guides formulation selection; a low-TMB subgroup without \emph{FGF3} or \emph{RECQL4} alterations with longer survival on ribociclib in breast cancer; and a three-gene signature (\emph{PIK3CA}, \emph{ATM}, \emph{NCOR1}) associated with longer survival on carboplatin in ovarian cancer (Section~\ref{sec:case-studies}). A literature search spanning more than 332 million scientific documents found no prior report for 82\% of these associations (Section~\ref{sec:literature-validation}) supporting novelty of these biomarkers. We also publicly release a subset of the candidate biomarkers discovered by \ourmethod, evaluate the method on held-out cohorts, and assess the discovered associations in an independent dataset.
\end{enumerate}

\section{Related Work}

\paragraph{LLMs for scientific discovery and hypothesis generation.}
Recent advances in LLMs have enabled increasingly autonomous scientific discovery systems capable of generating hypotheses, synthesizing literature, designing experiments, and interacting with scientific tools \citep{lu2024scientist,gottweis2025accelerating,boiko2023autonomous,bran2024augmenting,roohani2024biodiscoveryagent,swanson2025virtual,ghareeb2025robin,gao2024empowering,skarlinski2024language}. These systems leverage the scientific knowledge and reasoning capabilities of pretrained LLMs to explore research questions, propose candidate discoveries, and guide experimental investigation. Some approaches further incorporate experimental observations to iteratively refine hypotheses or prioritize subsequent experiments \citep{gottweis2025accelerating,roohani2024biodiscoveryagent,bran2024augmenting}.
However, existing approaches often rely on language-based assessments of scientific plausibility and novelty, which can be subjective and may not reflect empirical validity. Moreover, feedback is typically used to guide inference-time exploration rather than systematically improve the underlying model's discovery capabilities. \ourmethod addresses these limitations by integrating statistical verification into the learning process, using evidence from observed patient outcomes as a verifiable reward, enabling an LLM to generate hypotheses grounded in real-world clinical evidence.

\paragraph{Subgroup identification and heterogeneous treatment effects.}
Identifying patient subgroups with distinct clinical outcomes or treatment responses is a central objective of precision medicine. Classical subgroup analyses have long been used to investigate such differences, although exploratory analyses are particularly susceptible to spurious associations and false discoveries \citep{assmann2000subgroup,wang2007statistics,ioannidis2005why}. To enable systematic subgroup discovery, statistical and machine-learning approaches have introduced recursive partitioning, tree-based methods, and heterogeneous treatment effect estimators \citep{su2009subgroup,foster2011subgroup,lipkovich2011subgroup,lipkovich2016tutorial,hill2011bayesian,athey2016recursive,wager2018estimation,kunzel2019metalearners, argaw22}. Complementary frameworks, including target-trial emulation and multiple-testing correction, provide methodological tools for reducing bias and controlling false discoveries in observational analyses \citep{hernan2016using,benjamini1995controlling}. However, systematically exploring interactions among clinical, molecular, and patient characteristics presents a combinatorial challenge: the number of potential subgroups grows rapidly with the number of features considered. Conventional approaches typically rely on predefined covariates and algorithmic search strategies, with limited ability to incorporate broader biomedical knowledge when proposing candidate relationships. \ourmethod addresses this limitation by combining knowledge-guided hypothesis generation with empirical statistical verification. Rather than exhaustively enumerating candidate subgroups, the model proposes biologically informed combinations of patient characteristics and evaluates their associations with observed clinical outcomes through survival analysis. This enables the search process to be guided by both biomedical knowledge and evidence from real-world patient populations.

\paragraph{Reinforcement learning with verifiable rewards.}
Reinforcement learning has emerged as an effective approach for improving LLM capabilities, progressing from optimization against human preferences \citep{ouyang2022training} to training with automatically verifiable rewards in domains such as mathematics and programming \citep{shao2024deepseekmath,lambert2024tulu,guo2025deepseek,openai2025competitive}. Outcome- and process-based supervision provide complementary mechanisms for learning from verifiable feedback \citep{uesato2022solving,lightman2023let}. Nevertheless, reward-based optimization remains vulnerable to reward hacking, overoptimization, and spurious learning signals \citep{gao2022scaling,skalse2022defining,shao2025spurious}. Moreover, most applications of verifiable rewards focus on tasks for which correctness can be determined against a known answer or an explicitly defined solution criterion. Scientific discovery presents a fundamentally different setting: the objective is not to recover a predetermined answer, but to identify previously unknown relationships supported by empirical evidence. \ourmethod extends reinforcement learning with verifiable rewards to this open-ended setting by using statistical analyses of observed patient outcomes as the source of feedback. Instead of rewarding agreement with known discoveries or subjective assessments of plausibility, the model learns from the empirical support for its generated hypotheses, connecting hypothesis generation, statistical verification, and model improvement within a unified framework.

\section{\ourmethod}
\label{sec:environment}
\label{sec:method}

We frame biomedical discovery as a statistically verifiable reinforcement learning problem. Given a patient population and a list of all variables captured throughout the patient journey, an LLM must reason across these variables and propose hypotheses that stratify the population into two subgroups with maximally different clinical outcomes. The LLM interacts with clinical data through the \ourmethod harness, which provides tools to retrieve features, inspect value distributions, assess single-feature survival associations, and evaluate candidate subgroup rules by returning subgroup sizes and adjusted survival estimates. At the end of a  rollout each proposed hypothesis is evaluated against real observed patient outcomes with the results of the statistical test serving as the reinforcement learning reward, which LLMs leverage to improve themselves without any additional human annotation or expert feedback.  Below, we describe each component.

\subsection{Data and Cohort Construction}
\label{sec:cohorts}

We assembled a cohort using data from the Providence health system, comprising 51 hospitals and more than 1,000 clinics across seven U.S. states. Following institutional review board approval, patient notes were structured using LLM-based frameworks \citep{preston2023structuring,wong2025universal}. The resulting dataset integrates longitudinal clinical information, including structured clinical variables, laboratory measurements, performance status, treatment history, molecular biomarkers, and imaging data, with information extracted from both structured records and unstructured clinical notes.

The features available in each individual environment fall into four types. \emph{Clinical features} (Table~\ref{tab:supp_clinical_features}) include  measurements collected at or near treatment initiation, namely age, Eastern Cooperative Oncology Group (ECOG)  performance status, and routine laboratory values (albumin, alkaline phosphatase, liver enzymes, bilirubin, hemoglobin, and peripheral blood cell counts), together with binary indicators for sex, smoking status, central nervous system metastasis, and clinically reported biomarker categories for PD-L1 expression, tumor mutational burden (TMB), and microsatellite instability (MSI). \emph{Molecular features} (Table~\ref{tab:supp_molecular_features}) are  indicators of the presence of an alteration in each of 490 genes, such as \emph{EGFR}, \emph{KRAS}, \emph{STK11}, or \emph{TP53}, as documented in tumor sequencing reports. \emph{HLA features} (Table~\ref{tab:supp_hla_features}) are binary indicators of the HLA class I alleles (HLA-A, HLA-B, and HLA-C) recorded for each patient. Finally, \emph{virtual tumor immune microenvironment (vTIME) features} (Table~\ref{tab:supp_gigatime_features}) were obtained by retrieving the hematoxylin and eosin (H\&E)-stained whole-slide images associated with each patient, acquired within 6 months of the treatment start date, and processing them with GigaTIME \citep{valanarasu2026multimodal}, a multimodal model that translates routine H\&E slides into virtual multiplex immunofluorescence profiles. This yields continuous estimates of 20 tissue markers covering immune cell populations (e.g., CD3, CD8, CD20, and CD68), immune checkpoints (PD-1 and PD-L1), proliferation and apoptosis (Ki-67, PHH3, and caspase-3), and epithelial and stromal compartments (cytokeratin and transgelin).

Cohorts were extracted with a pipeline that returns one record per patient, treatment start date, drug, and cancer site, aligns each feature to the treatment start date (typically within 6 months), and measures overall survival from treatment initiation to death, censoring patients alive at last contact. We constructed 51 cancer type--treatment cohorts, 37 used for reinforcement learning and 14 held out, spanning 8 cancer types, 29 drugs, and 36,542 patients from more than 1,000 clinical sites (Appendix~\ref{app:dataset}).

\subsection{Hypothesis Representation}
A hypothesis describes a patient subgroup through a short list of conditions, all of which must hold. Each condition compares a single patient feature against a value, for example, whether a \emph{KRAS} alteration is present (a binary feature) or whether the GigaTIME-estimated CD8 signal lies above a given threshold (a continuous feature). Binary features are tested for equality, whereas continuous features are tested with inequalities against a threshold within the range observed in the cohort.  Conditions are built from clinical, molecular, HLA, and GigaTIME features. Certain routine laboratory values and clinical characteristics (such as age, sex, ECOG performance status, stage, smoking, and treatment history) are not used as hypothesis features. We excluded these features after preliminary experiments showed that these features primarily captured trivial general patient health and disease severity allowing models to identify broad survival indicators rather than disease- or treatment-specific associations.

Applying a hypothesis to a cohort divides the eligible patients into two groups: patients who satisfy all conditions (the hypothesis-defined subgroup) and patients who do not (its complement). Missing values are excluded rather than treated as negative. To ensure that the comparison is statistically meaningful, a hypothesis is evaluated only if both groups contain at least $N_{\mathrm{pat}}$ unique patients and at least $N_{\mathrm{evt}}$ patients with an observed death; during training, $N_{\mathrm{pat}}=20$ and $N_{\mathrm{evt}}=5$.

\subsection{Survival-Based Hypothesis Evaluation}
\label{sec:evaluation}
We then assess whether patients in a hypothesis-defined subgroup have different overall survival compared with the remaining eligible patients receiving the same treatment. Overall survival is measured from treatment initiation to death, with patients alive at last contact treated as right-censored. We fit a Cox proportional hazards model \citep{cox1972regression}, adjusting for covariates recorded at treatment initiation like age, ECOG performance status, CNS metastasis, sex, and smoking history. These adjustments help account for baseline differences in patient health and disease severity reducing the likelihood that discovered associations merely reflect established prognostic factors. We report the adjusted hazard ratio (HR) for subgroup membership, its 95\% Wald confidence interval, and $p$-value, where HR $<1$ indicates lower mortality hazard and HR $>1$ indicates higher mortality hazard. As survival outcomes are already observed, hypothesis evaluation is fully automated and does not require any expert annotations.

\subsection{Reward Design}
\label{sec:reward}
The reward encourages the LLM to interact with tools to propose hypotheses that are statistically supported and well reasoned. It is computed in the following steps.

\paragraph{Eligibility gate.} A hypothesis is eligible for reward only if it satisfies all of the following criteria: (i) it uses only permitted features (ii) both groups contain at least $N_{\mathrm{pat}}$ patients and $N_{\mathrm{evt}}$ observed deaths (iii) the adjusted Cox model yields a finite hazard ratio (HR), $p$-value, and confidence interval and (iv) the 95\% confidence interval of the HR excludes unity, indicating a statistically supported difference in survival between the two groups. We write $G(H)=1$ if all checks pass and $G(H)=0$ otherwise. A hypothesis that fails the gate receives zero total reward, including the tool, reasoning, and survival curve terms below so that none of these terms can be earned without a supported finding.

\paragraph{Statistical reward.} For hypotheses that satisfy the eligibility criteria, the statistical reward combines effect size and strength of statistical evidence. The former is quantified by the deviation of the HR from unity in either direction, and the latter by the $p$-value. Also, strength of statistical evidence is capped so that extremely small $p$-values do not dominate the reward:
\begin{equation}
R_{\mathrm{stat}}(H) = \alpha\,\textcolor{effectcolor}{\underbrace{\kappa_E\,|\ln \mathrm{HR}|}_{\text{effect size}}} + (1-\alpha)\,\textcolor{evidencecolor}{\underbrace{\kappa_V\min\left(-\log_{10} p,\;\tau_p\right)}_{\text{statistical evidence}}}.
\end{equation}

\paragraph{Tool use and reasoning.} The model receives a bonus for inspecting feature definitions with the feature-detail tool, for testing a candidate with the cohort-evaluation tool, and for producing a well-formed reasoning block of appropriate length:
\begin{equation}
R_{\mathrm{use}}(H) = \rho_D\,\mathbf{1}\{\text{feature-detail tool used}\} + \rho_C\,\mathbf{1}\{\text{cohort tool used}\} + \rho_R\,\mathbf{1}\{\text{valid reasoning}\} + L(t),
\end{equation}
where $L(t)$ rewards a reasoning length $t$ up to a target of $t^{\ast}$ tokens. Each tool bonus is binary so that repeated calls earn no additional reward. The feature-detail tool returns the definition, value distribution, and scale of a feature, together with its single-feature survival association in the cohort. The cohort evaluation tool applies a complete candidate rule to the cohort and returns the sizes of the resulting subgroups, their adjusted survival estimates, and the separation of their survival curves.

\paragraph{Reward bounding and subgroup balance.}
Hypotheses that identify very small subgroups can yield large but unstable hazard ratios. To discourage such hypotheses, we introduce a balance score that measures how evenly patients and observed deaths are distributed between the subgroup and its complement:
\begin{equation}
B = \omega_{\mathrm{pat}}\frac{4n_1n_0}{(n_1+n_0)^2}
+ \omega_{\mathrm{evt}}\frac{4d_1d_0}{(d_1+d_0)^2},
\end{equation}
where $n_1$ and $n_0$ denote the patient counts, $d_1$ and $d_0$ denote the death counts, and $\omega_{\mathrm{pat}}+\omega_{\mathrm{evt}}=1$. The balance score ranges from zero to one, with higher values indicating a more balanced partition of the patient population.

We then combine the statistical and usage rewards and apply a saturating transformation to prevent any single hypothesis from receiving a disproportionately large reward. The resulting reward is adjusted by the balance score to favor hypotheses with well-supported subgroups:
\begin{equation}
C(H) = M\left(1-\exp\!\left[
-\frac{R_{\mathrm{stat}}(H)+R_{\mathrm{use}}(H)}{\tau_R}
\right]\right)\frac{1+\lambda_B B}{1+\lambda_B},
\end{equation}
where $M$ sets the maximum reward, $\tau_R$ controls how quickly the reward saturates, and $\lambda_B$ determines the extent to which imbalanced subgroups are penalized.

\paragraph{Survival curve separation and treatment specificity.} Two further terms reward hypotheses whose groups remain separated over the whole follow-up period and whose effect is specific to the cohort's treatment. The first is the normalized integrated absolute difference between the Kaplan--Meier curves of the two groups,
\begin{equation}
A(H)=\frac{1}{T}\int_0^T\bigl|\hat S_1(t)-\hat S_0(t)\bigr|\,dt\in[0,1].
\end{equation}
The second component, $D(H)\in[0,1]$, captures treatment specificity by measuring whether the survival association of a subgroup differs across treatments for the same cancer type. For each prespecified alternative treatment, we quantify this difference using the treatment-by-subgroup interaction in the treatment-stratified Cox model described in Section~\ref{sec:discovery-def}. The resulting estimates are shrunk toward zero to account for statistical uncertainty and averaged across alternative treatments.

\paragraph{Final reward.} The terms are combined as
\begin{equation}
R(H) = G(H)\,\bigl[\,C(H) + \lambda_A\,A(H) + \lambda_D\,D(H)\,\bigr].
\end{equation}
With the parameter values used in our experiments, $0\le R(H)\le 9.5$. We arrived at this final reward through iterative experimentation mainly to ensure that each capability essential for effective hypothesis discovery is appropriately incentivized.

\subsection{Policy Optimization with GRPO}
We train the model with Group Relative Policy Optimization (GRPO; \citealp{shao2024deepseekmath}). For each cohort prompt, the model generates a group of candidate hypotheses, and each candidate is scored using the reward above. Rather than relying on absolute reward values, GRPO compares each candidate with the others in its group, increasing the likelihood of hypotheses that score above the group average and decreasing the likelihood of those that score below it. Over the course of training, this relative feedback guides the model toward regions of the hypothesis space that are more likely to identify patient subgroups with distinct treatment outcomes.

\section{Experimental Setup}
\label{sec:setup}

\subsection{Baselines}

We compare \ourmethod 27B, obtained by post-training Qwen3.8-27B with reinforcement learning in the \ourmethod environment against five models: MedGemma~1.5 (4B) and MedGemma~2 (26B), two medically adapted open-source models; Qwen3.5 (9B); Qwen3.8 (27B),  and  GPT-6.2 Astra with maximum reasoning effort. All models use a sequential inference framework capped at 50 attempts per cohort in which each attempt is aware of the hypothesis proposed and the outcome of the hypothesis  on the earlier attempts in the same cohort. As the harness is itself a contribution of \ourmethod, none of the baseline models have access to the tools of the harness but can build their own tools.

\subsection{Evaluation Settings}

We evaluate each model in two settings. In \emph{test-time discovery}, models search 31 cancer type--treatment cohorts drawn from those used during reinforcement learning and hypotheses generated are scored on the same training patients. This setting reflects the intended use of \ourmethod as a discovery engine applied to an institution's existing data, in which the cohort under study is the object of the search rather than a sample from a benchmark.  In \emph{held-out validation}, models search 14 cohorts that \ourmethod has never seen during reinforcement learning which makes this an out-of-distribution (OOD) test. The patients of each held-out cohort are split into a proposal set, on which the tools report results during the search and a held-out test set of patients the model never sees on which every hypothesis is scored. Held-out validation therefore tests whether the discovery ability learned during reinforcement learning transfers to new cohorts and to patients used neither for training nor for search. Each cohort receives 50 attempts per model, giving 1,550 attempts in test-time discovery and 700 in held-out validation. The evaluated cohorts are listed in Appendix~\ref{app:eval-protocol} (Tables~\ref{tab:train-cohorts} and~\ref{tab:test-cohorts}), and all cohorts in Appendix~\ref{app:dataset}. Each attempt generates a hypothesis with an unrestricted number of conditions, although we prompt the model to favor one to three conditions to encourage simplicity and clinical interpretability.

\subsection{From Hypothesis to Hit}
\label{sec:discovery-def}

Each attempt must satisfy four criteria to count as a \emph{hit}, defined as a statistically supported and clinically meaningful association. (i) \emph{Validity}: the hypothesis specifies a well-formed rule using features available in the cohort;
(ii) \emph{Uniqueness}: the hypothesis does not duplicate an earlier rule or identify a nearly identical patient subgroup within the same cohort;
(iii) \emph{Testability}: both the subgroup and its complement contain at least 10 patients and 3 observed deaths; and
(iv) \emph{Statistical support}: the hypothesis identifies a statistically supported difference in survival between the subgroup and its complement, as evaluated using the adjusted Cox model described in Section~\ref{sec:evaluation}.

A \emph{prognostic hit} is a testable hypothesis whose subgroup has significantly different survival from the remaining patients (adjusted $p < 0.05$) with HR $\leq 0.67$ or $\geq 1.5$. A \emph{predictive hit} is a prognostic hit that additionally exhibits treatment specificity meaning that the subgroup's survival association differs across treatments for the same cancer. To assess treatment specificity, we fit a Cox model on patients receiving either the cohort's treatment ($T_i = 1$) or a prespecified alternative treatment ($T_i = 0$). The model is stratified by treatment, allowing each treatment to have its own baseline hazard:
\begin{equation}
    h_i(t) = h_{0,T_i}(t)\,\exp\left\{\beta B_i + \delta B_i T_i + \gamma^\top X_i\right\},
\end{equation}
where $B_i$ indicates subgroup membership and $X_i$ the adjustment covariates. The subgroup's hazard ratio is $e^{\beta}$ on the alternative and $e^{\beta+\delta}$ on the cohort's treatment, so $e^{\delta}$ is the ratio between the two. A predictive hit requires this ratio to differ from one (interaction $p < 0.05$) against  alternative treatments for the same cancer type.

\subsection{Evaluation Metrics}

We evaluate discovery performance using the number of \emph{unique hypotheses} and three hit-based metrics. The \emph{prognostic hit rate} and the \emph{predictive hit rate} are the percentages of all attempts that yield a prognostic or a predictive hit, respectively. All attempts are included in the denominator, so invalid outputs, repeated hypotheses, untestable subgroups, and failed statistical fits count against the model, with each hit counted only once. We also report the \emph{cohort hit rate}, defined as the percentage of cohorts in which the model has at least one prognostic or predictive hit within 50 attempts.

\subsection{Training Details}

\ourmethod 27B was obtained by post-training Qwen3.8-27B with GRPO on NVIDIA H100 GPUs, using the AdamW optimizer with a learning rate of $1\times10^{-6}$. The reward is defined in Section~\ref{sec:reward}, and the cohort lists are given in Appendix~\ref{app:eval-protocol}.

\section{Results}

\label{sec:results}

\subsection{Performance}
\label{sec:main-results}

\begin{figure}[t]
    \centering
    \includegraphics[width=\linewidth]{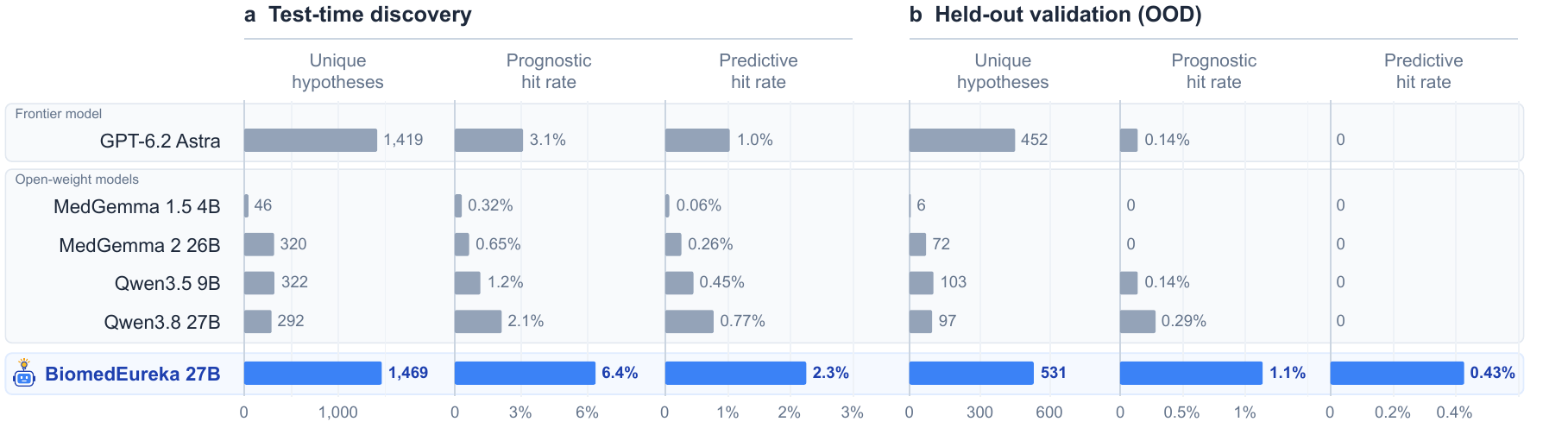}
    \caption{\textbf{Discovery performance of \ourmethod 27B and baseline models.} (a) Test-time discovery on the 31 cohorts used during reinforcement learning (50 attempts per cohort). (b) Out-of-distribution (OOD) held-out validation on 14 cancer type--drug cohorts never seen during reinforcement learning (50 attempts per cohort). Unique hypotheses: distinct rules after removing repeats. Prognostic hit rate: percentage of attempts yielding a testable hypothesis with adjusted Cox $p < 0.05$ and HR $\leq 0.67$ or $\geq 1.5$. Predictive hit rate: percentage of attempts yielding a prognostic hit with a treatment-interaction $p < 0.05$ against an alternative treatment. }
    \label{fig:eval-bars}
\end{figure}

Figure~\ref{fig:eval-bars} compares \ourmethod 27B with the five baseline models on unique hypotheses and on the prognostic and predictive hit rates (Section~\ref{sec:setup}) across both the test-time discovery settings as well as the out-of-distribution held-out validation settings. \ourmethod 27B achieved the highest value on all three metrics in both settings (Figure~\ref{fig:eval-bars}). In test-time discovery, it generated 1,469 unique hypotheses and reached a prognostic hit rate of 6.4\% and a predictive hit rate of 2.3\%. The strongest baseline, GPT-6.2 Astra, reached 3.1\% and 1.0\%, respectively. Compared with its base model, Qwen3.8 27B, \ourmethod 27B nearly tripled both hit rates (from 2.1\% to 6.4\% and from 0.77\% to 2.3\%) and increased unique hypotheses fivefold (from 292 to 1,469). The most recent medical model, MedGemma~2 26B, reached only 0.65\% and 0.26\%, below both general-purpose Qwen models, suggesting that medical domain adaptation alone does not confer the ability to discover new associations in patient data.

The advantage persisted in out-of-distribution held-out validation, which tests generalization: every held-out cohort is an cancer type--drug pair \ourmethod never saw during training and hypotheses are scored on patients used neither for training nor for search. On these unseen cohorts, \ourmethod 27B generated 531 unique hypotheses and reached prognostic and predictive hit rates of 1.1\% and 0.43\% compared with at most 0.29\% and 0\% for any baseline. Its base model reached a prognostic hit rate of 0.29\% and had no predictive hits, and neither MedGemma~1.5 nor MedGemma~2 had any hits. All models had lower hit rates on held-out cohorts than on training cohorts including GPT-6.2 Astra, so the drop is not specific to \ourmethod 27B. This could also be due to the stricter design of held-out validation in which hypotheses found on the proposal set must replicate on a separate, smaller set of test patients which lowers statistical power. The relative advantage of \ourmethod 27B was maintained: its prognostic hit rate was about four times that of the best baseline and no baseline had a predictive hit.

\begin{figure}[htbp]
    \centering
    \includegraphics[width=\linewidth]{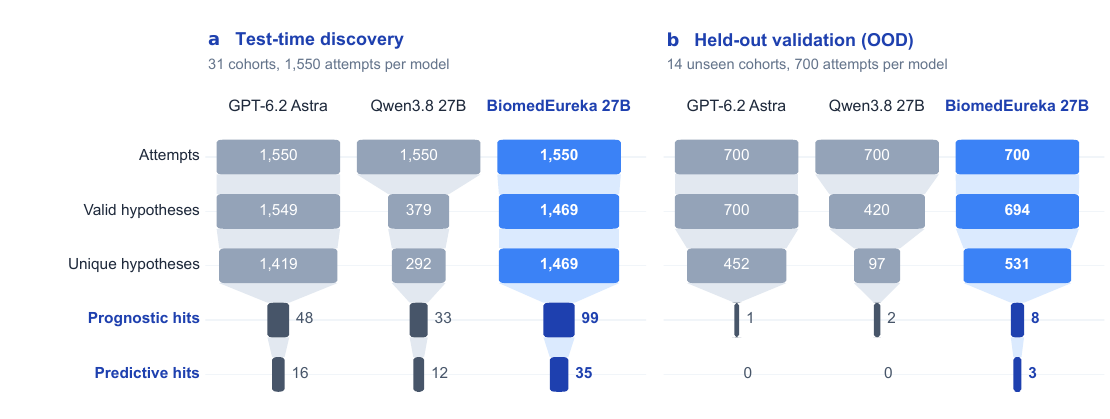}
    \caption{\textbf{From hypothesis to hit.} Number of attempts that pass each successive check (Section~\ref{sec:discovery-def}) for GPT-6.2 Astra, the base model Qwen3.8 27B, and \ourmethod 27B, in (a) test-time discovery and (b) out-of-distribution held-out validation. Bar widths are proportional to the square root of the count; numbers give the counts.}
    \label{fig:funnel}
\end{figure}

\begin{figure}[t]
    \centering
    \includegraphics[width=\linewidth]{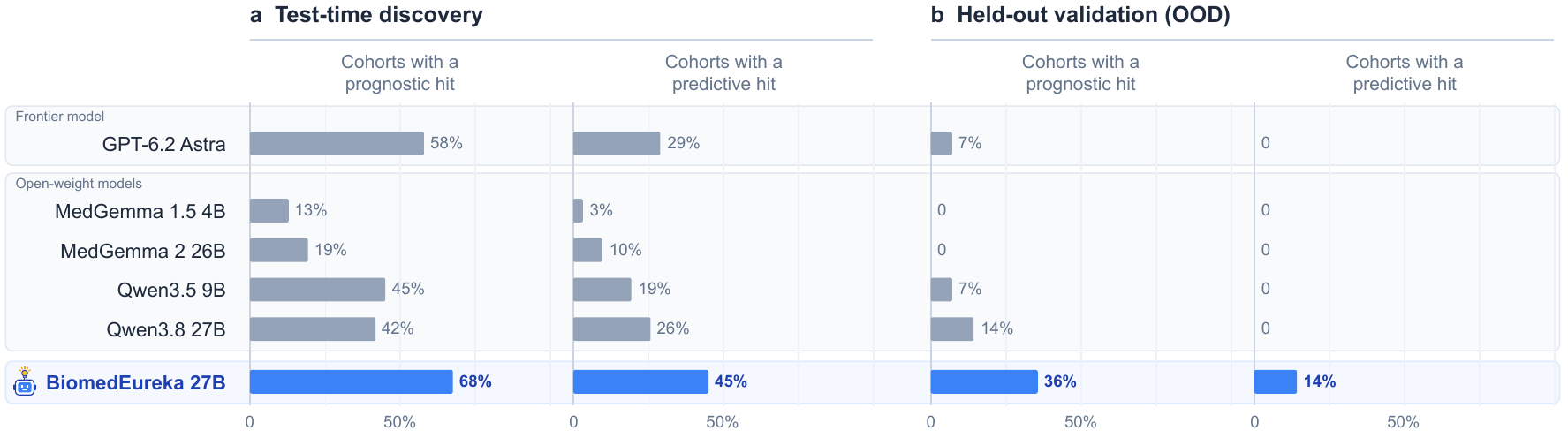}
    \caption{\textbf{Cohort hit rate.} Percentage of cohorts in which each model had at least one prognostic hit or at least one predictive hit within 50 attempts, in (a) test-time discovery (31 cohorts) and (b) out-of-distribution held-out validation (14 unseen cohorts).}
    \label{fig:eval-cohort}
\end{figure}
\paragraph{From hypothesis to hit.} Figure~\ref{fig:funnel} follows the attempts of each system through the checks that turn a proposed hypothesis into a hit. The systems lose attempts at different stages. The base model, Qwen3.8 27B, fails at the first check: 1,171 of its 1,550 test-time discovery attempts did not yield a valid hypothesis. GPT-6.2 Astra generated valid and predominantly unique hypotheses but often combined conditions in overly specific ways resulting in hypotheses that no patients in the cohort satisfied and that therefore could not be evaluated.\ourmethod 27B produced a valid, unique hypothesis in 1,469 attempts, which yielded 99 prognostic and 35 predictive hits.

\paragraph{Treatment specificity of predictive hits.} Across the 38 distinct predictive hits of \ourmethod 27B, the subgroup's hazard ratio on the cohort's treatment differed from that on the alternative treatment by a median of 3.0-fold, and in 29 of them (76\%) the association reversed direction on the alternative, for example longer survival on the cohort's drug but shorter survival on the alternative. Predictive hits thus point to patients for whom the choice between drugs, not only the cancer, is associated with survival (Candidates 1, 2, 5, and 8 in Section~\ref{sec:case-studies}).

\paragraph{Cohort hit rate.} Because hits are rare for every model, we also measured how often each model had at least one hit in a cohort within its 50 attempts (Figure~\ref{fig:eval-cohort}). In test-time discovery, \ourmethod 27B had a prognostic hit in 68\% of cohorts and a predictive hit in 45\%, compared with 58\% and 29\% for GPT-6.2 Astra, 42\% and 26\% for its base model, Qwen3.8 27B, and 19\% and 10\% for MedGemma~2 26B. On held-out cohorts, it had a prognostic hit in 36\% of cohorts and a predictive hit in 14\%, compared with at most 14\% and 0\% for any baseline.

\begin{figure}[!tp]
    \centering
    \includegraphics[width=\linewidth]{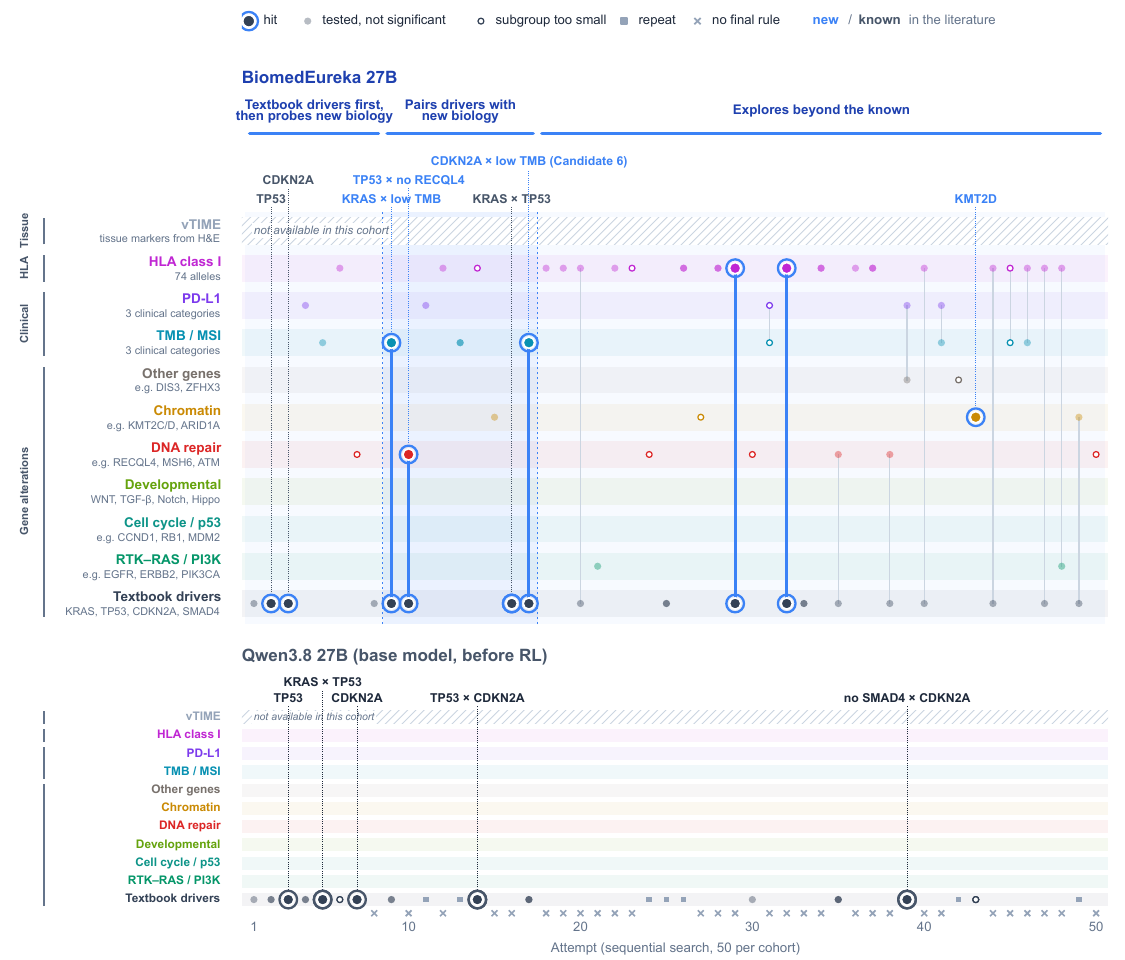}
    \caption{\textbf{Learning to look beyond textbook biology.} One search of 50 attempts in the 5-FU-treated pancreatic cancer cohort by \ourmethod 27B (top) and its base model, Qwen3.8 27B (bottom). Each column is one attempt; dots mark the feature groups its rule uses, and circled dots are hits. Blue labels mark hits with no prior report in the literature (Section~\ref{sec:literature-validation}) and grey labels hits already reported.  }
    \label{fig:search-trajectory}
\end{figure}
\paragraph{Hits over the search.} Figure~\ref{fig:search-space}c shows how hits accumulate over the 50 attempts per cohort in test-time discovery. GPT-6.2 Astra and Qwen3.8 27B accumulated hits slowly, reaching 48 and 33 prognostic and 16 and 12 predictive hits after 50 attempts. \ourmethod 27B made as many prognostic hits within its first 17 attempts as GPT-6.2 Astra, the strongest baseline, made in all 50, and it continued to find new hits throughout the search, reaching 99 statistically supported prognostic associations and 35 predictive ones. Additional search budget therefore continues to translate into additional hits.

Training with outcome-based rewards in the \ourmethod environment rewards hypotheses that hold up in patient data, whether or not they have been described before. Figure~\ref{fig:search-trajectory} illustrates the difference in the 5-FU-treated pancreatic cancer cohort. The base model, Qwen3.8 27B, stays with what it already knows: it proposes rules only from the four textbook driver genes of pancreatic cancer and recovers their known associations, and in its other attempts it could not arrive at a final rule within the 2,048-token generation budget. \ourmethod 27B starts from the same drivers but, building on the results of its earlier attempts, moves beyond them, testing immune and DNA-repair markers and, from its ninth attempt onward, pairing the drivers with immune, genomic-instability, DNA-repair, and chromatin markers. Its rules reach 8 of the 10 feature groups available in this cohort, and 6 of its 9 hits, including Candidate 6, have no prior report in the literature. The shift is not limited to this cohort: across the 31 cohorts, the share of valid attempts of \ourmethod 27B that use a feature beyond the cancer's textbook drivers rises from 79\% in its first ten attempts to 96\% in its last ten, whereas it remains between 36\% and 64\% for the base model.

\subsection{Literature Validation}
\label{sec:literature-validation}
To assess whether the statistically supported associations found by \ourmethod had been previously reported, we searched the published literature using Paperclip \citep{gxl2026paperclip}: an agent-based literature search tool covering more than 332 million scientific documents -  11 million papers, 225,000 FDA documents, 1 million clinical trials, 170 million patent publications, and 150 million scientific abstracts. We evaluated all 107 distinct associations found by \ourmethod 27B, including 38 predictive ones. For each association, we conducted two searches: one restricted to the same cancer type and treatment, and another covering the same cancer type regardless of treatment. Paperclip retrieved up to 100 papers per search and classified each as supporting, refuting, reporting mixed evidence, or unclear or irrelevant. We considered an association to have no prior evidence if none of the retrieved papers supported or refuted the association or reported mixed evidence.

\begin{figure}[!htb]
    \centering
    \includegraphics[width=0.78\linewidth]{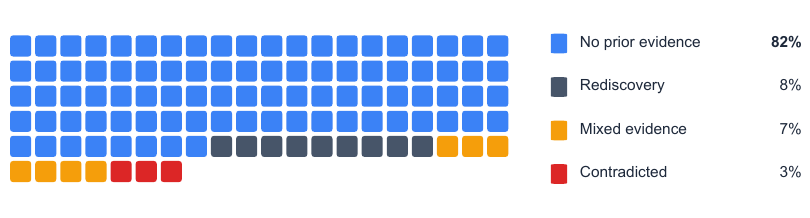}
    \caption{\textbf{Literature validation of statistically supported associations.} Each square is one of the 107 distinct associations found by \ourmethod 27B, coloured by the evidence that Paperclip retrieved in two searches, within the same cancer type and treatment and within the same cancer type under any treatment. No prior evidence: no supporting, refuting, or mixed paper in either search; rediscovery: at least one supporting paper and none refuting; mixed evidence: both supporting and refuting papers, or only mixed or null results; contradicted: at least one refuting paper and none supporting.}
    \label{fig:litval}
\end{figure}

For 102 of the 107 associations (95\%), Paperclip found no prior evidence within the same cancer type and treatment, and for 90 (84\%) it found none within the same cancer type under any treatment. Overall, 88 associations (82\%) had no prior evidence at either level, 9 (8\%) were rediscoveries of published associations, 7 met mixed evidence, and 3 were contradicted (Figure~\ref{fig:litval}).

\paragraph{Rediscoveries.} The rediscoveries included established prognostic markers in pancreatic cancer, namely \emph{CDKN2A} inactivation \citep{tang2015clinicopathological,qian2018association} and \emph{TP53} alteration under 5-FU-based chemotherapy \citep{kim2024prognostic}, both alone and as co-occurring \emph{KRAS} and \emph{TP53} alterations \citep{datta2022distinct}. \ourmethod recovers these associations from routine-care data, without being told about them, indicating that its associations are anchored in real biology.

\begin{figure}[!htb]
    \centering
    \includegraphics[width=\linewidth]{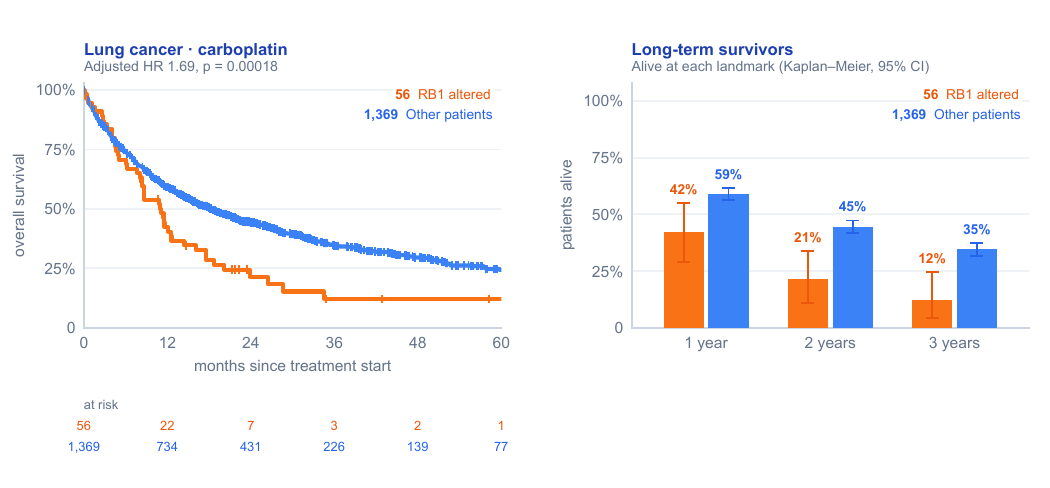}
    \caption{\textbf{Rediscovery: \emph{RB1} alteration and overall survival in carboplatin-treated lung cancer.} \textbf{a}, Kaplan--Meier curves for patients with an \emph{RB1} alteration (orange, $n = 56$) and all other profiled patients (blue, $n = 1{,}369$); the HR comes from the adjusted Cox model. \textbf{b}, Patients alive at one, two, and three years. The adverse association agrees with a published single-institution study of 195 patients with advanced non-small-cell lung cancer, 16 of whom carried an \emph{RB1} mutation \citep{bhateja2019retinoblastoma}; \ourmethod recovered it in a cohort seven times larger, restricted to one treatment.}
    \label{fig:rediscovery-rb1}
\end{figure}

As a case study, we present the rediscovery of \emph{RB1} as an adverse marker in lung cancer. The retinoblastoma protein (RB1) restrains cell-cycle progression at the G1/S checkpoint and \emph{RB1} inactivation is nearly universal in small-cell lung cancer and characterizes \emph{EGFR}-mutant adenocarcinomas that undergo small-cell transformation under targeted therapy \citep{niederst2015rb}. In test-time discovery in the carboplatin-treated lung cancer cohort, the first nine hypotheses proposed by \ourmethod all identified subgroups with favourable survival; on its tenth attempt it proposed a single adverse marker: an \emph{RB1} alteration. The 56 patients with this alteration had significantly shorter overall survival than the remaining 1,369 (adjusted HR 1.69, 95\% CI 1.29--2.23, $p = 1.8\times10^{-4}$; Figure~\ref{fig:rediscovery-rb1}a), with a median overall survival of 11.1 versus 18.3 months. Few became long-term survivors: 21\% were alive at two years and 12\% at three years, compared with 45\% and 35\% of the remaining patients (Figure~\ref{fig:rediscovery-rb1}b). The same adverse association was reported in a single-institution study of 195 patients with stage III--IV non-small-cell lung cancer, selected by stage and the availability of genomic data rather than by treatment, in which the 16 patients with an \emph{RB1} mutation had a median overall survival of 8.3 versus 28.3 months (HR 2.59) \citep{bhateja2019retinoblastoma}. \ourmethod rediscovered this association with considerably more data: a cohort seven times larger, three and a half times as many altered patients (56, of whom 44 died) drawn from routine care across a multi-site health system rather than a single institution.

\paragraph{Mixed and contradicting evidence.} Mixed evidence arose where published studies disagree as for \emph{ERBB2} alteration under gemcitabine in bladder cancer which \ourmethod associated with longer survival and which has been linked to both better \citep{kim2024her2} and worse \citep{zhao2015prognostic} outcomes. Contradicted associations ran against published findings, for example longer survival with \emph{SMARCA4} alteration under carboplatin in lung cancer, whereas \emph{SMARCA4} deficiency has been associated with poor prognosis \citep{liang2023clinical}; such cases mark associations for scrutiny rather than confirmation.

\paragraph{Associations without prior evidence.} Most of \ourmethod's associations are new: for 82\% of them, the literature search retrieved no study that reported, refuted, or tested the association, including 95\% of the associations that combine two markers and 79\% of the predictive associations that link a subgroup to a specific treatment. These are associations between molecular, immune, and clinical characteristics and treatment outcome that have not been described before. In Section~\ref{sec:case-studies}, we examine eight candidate biomarkers, six from test-time discovery and two from held-out cohorts, together with their closest related work. Because the literature classifications are made by the retrieval system and were not independently adjudicated, the absence of retrieved evidence indicates that an association has not been reported, not that it is true.

\subsection{External Validation}
\label{sec:external-validation}
To independently validate the hits generated by \ourmethod, we sought to replicate the identified associations using data from an independent health system. We selected MSK-CHORD as it was the closest publicly available clinicogenomic real-world dataset linking targeted sequencing and longitudinal clinical information from 24,950 patients \citep{jee2024}. Of 107 original hits from \ourmethod, only 40 had fully measurable rules in MSK-CHORD. Using a shared adjustment set of sex, ECOG, smoking, and CNS metastasis, adjusted HRs were estimable for 33 hypotheses. Of these 33 hypotheses, 21 had the same direction of effect as in Providence, and 10 were also statistically significant in MSK-CHORD ($p<0.05$) with hazard ratios of similar direction. Figure~\ref{fig:msk_case_study} shows some of these replicated associations: \emph{APC} mutation in 5-FU-treated colorectal cancer (Providence HR 0.62 versus MSK-CHORD HR 0.78), \emph{ESR1} mutation in paclitaxel-treated breast cancer (2.34 versus 1.84), and \emph{KRAS} mutation without \emph{TP53} mutation in gemcitabine-treated pancreatic cancer from a held-out cohort (0.39 versus 0.66).

These replication rates are encouraging given the heterogeneity between the two datasets. Exact harmonization of the two datasets was not possible due to differences in source definitions of overall survival, assay coverage, clinical and genomic feature definitions and recording, missing data handling, and the availability of baseline covariates (such as age at treatment start, see Table~\ref{tab:msk_feature_overlap}). Despite these limitations, the replication of associations across two independently collected and substantially different real-world datasets provides encouraging evidence that \ourmethod can identify associations that extend beyond the health system in which they were discovered.

\raggedbottom
\section{Candidate Biomarkers}
\label{sec:case-studies}

We present eight candidate biomarkers identified by \ourmethod 27B with 50 attempts per cohort, six from test-time discovery and two from out-of-distribution held-out cohorts, each a prognostic or predictive hit (Section~\ref{sec:discovery-def}). Candidates 1--6 and 8 are held to a stricter threshold of at least 20 patients and 5 deaths per group.  Candidates 1, 2, 5, and 8 are predictive hits: for each, we also apply the same rule to patients on an alternative treatment for the same cancer, where the association is absent or reversed (grey panels).  For each, we note the closest published work. Kaplan--Meier curves show  survival over five years, with the number of patients at risk below each panel, and hazard ratios (HRs) come from the adjusted Cox model.

\subsection{Candidates from Test-Time Discovery}

\begin{figure}[H]
    \centering
    \includegraphics[width=\linewidth]{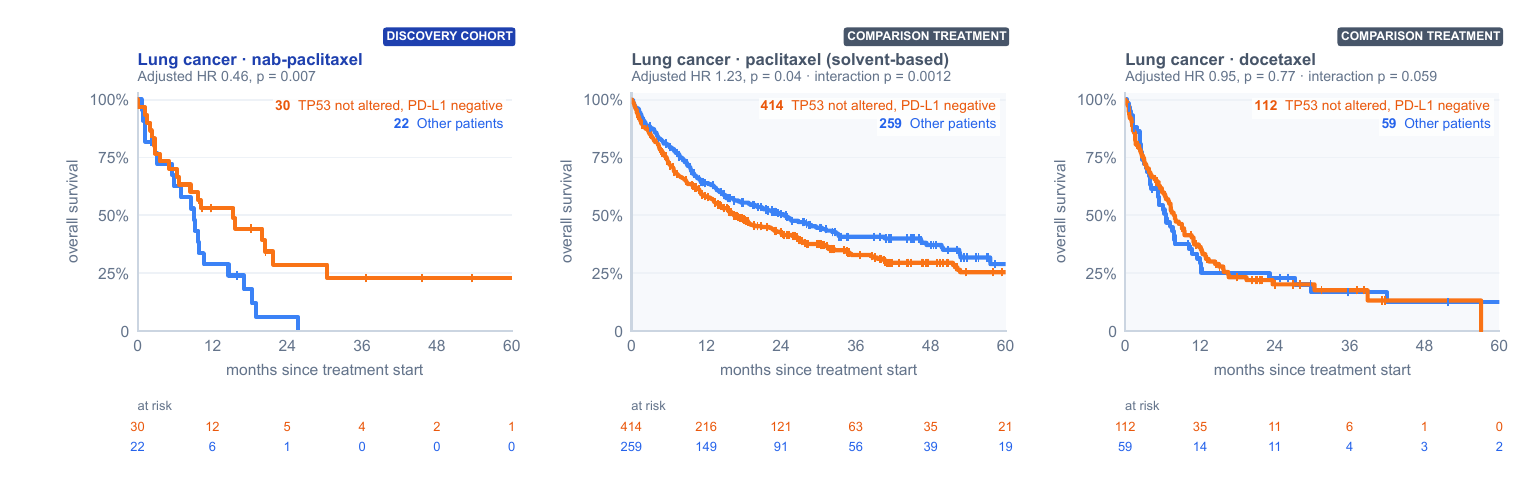}\\[4pt]
    \includegraphics[width=0.5\linewidth]{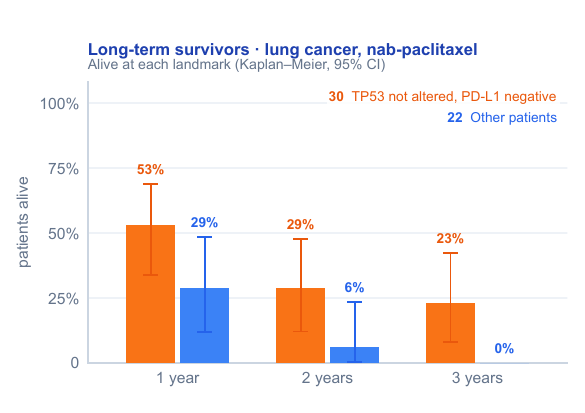}
    \caption{\textbf{A \emph{TP53}- and PD-L1-defined subgroup across taxanes in lung cancer.} \textbf{a}, Kaplan--Meier curves for PD-L1-negative patients without a \emph{TP53} alteration (orange) and all other patients (blue) among patients treated with nab-paclitaxel (left), solvent-based paclitaxel (middle), and docetaxel (right). Grey panels tagged \emph{comparison treatment} apply the same rule to patients on a comparison treatment; the candidate was identified in the panel tagged \emph{discovery cohort}. \textbf{b}, Patients alive at one, two, and three years under nab-paclitaxel.}
    \label{fig:cs-nabpac}
\end{figure}

\paragraph{Candidate 1: A \emph{TP53}- and PD-L1-defined subgroup shows favourable survival on nab-paclitaxel but not on solvent-based paclitaxel.}

Nab-paclitaxel and solvent-based paclitaxel deliver the same drug but nab-paclitaxel binds it to albumin nanoparticles rather than dissolving it in a castor-oil-based solvent. A randomized phase III trial compared the two, each combined with carboplatin as first-line treatment in 1,052 patients with advanced non-small-cell lung cancer \citep{socinski2012weekly}. Nab-paclitaxel shrank tumours more often (response rate 33\% versus 25\%) mainly in squamous histology, but did not significantly prolong survival (median overall survival 12.1 versus 11.2 months; HR 0.92, $p = 0.27$). The only subgroups with a survival benefit were defined clinically (patients aged 70 years or older), and no biomarker is used to choose between the two formulations.

In the nab-paclitaxel-treated lung cancer cohort, \ourmethod discovered a two-condition subgroup defined by negative PD-L1 status and the absence of a \emph{TP53} alteration. Patients meeting these criteria ($n=30$) had significantly longer overall survival than the remaining patients ($n=22$; adjusted HR 0.46, $p = 0.007$), with estimated 12-month survival of 53\% versus 29\%. This separation persisted over longer follow-up, with an estimated three-year survival of 23\% in the identified subgroup, whereas the Kaplan–Meier estimate for the remaining patients reached zero at 26 months (Figure~\ref{fig:cs-nabpac}b).

Notably, the favourable survival association was specific to nab-paclitaxel and did not extend to other taxanes (Figure~\ref{fig:cs-nabpac}a). Under solvent-based paclitaxel, the direction of the association was reversed. A joint model yielded subgroup HRs of 0.46 under nab-paclitaxel and 1.23 under solvent-based paclitaxel (HR ratio 0.37, interaction $p = 0.0012$). No significant survival association was observed under docetaxel (HR 0.95; interaction $p = 0.059$). If independently validated, this discovery could inform biomarker-guided selection between two widely used chemotherapy formulations enabling more personalized treatment decisions where no established molecular criteria currently exist.

\textit{Closest prior work:}  We found no prior report of a molecular marker, including \emph{TP53} or PD-L1 status that distinguishes outcomes between these formulations making Candidate 1 a novel hypothesis for comparisons of the two.

\begin{figure}[H]
    \centering
    \includegraphics[width=\linewidth]{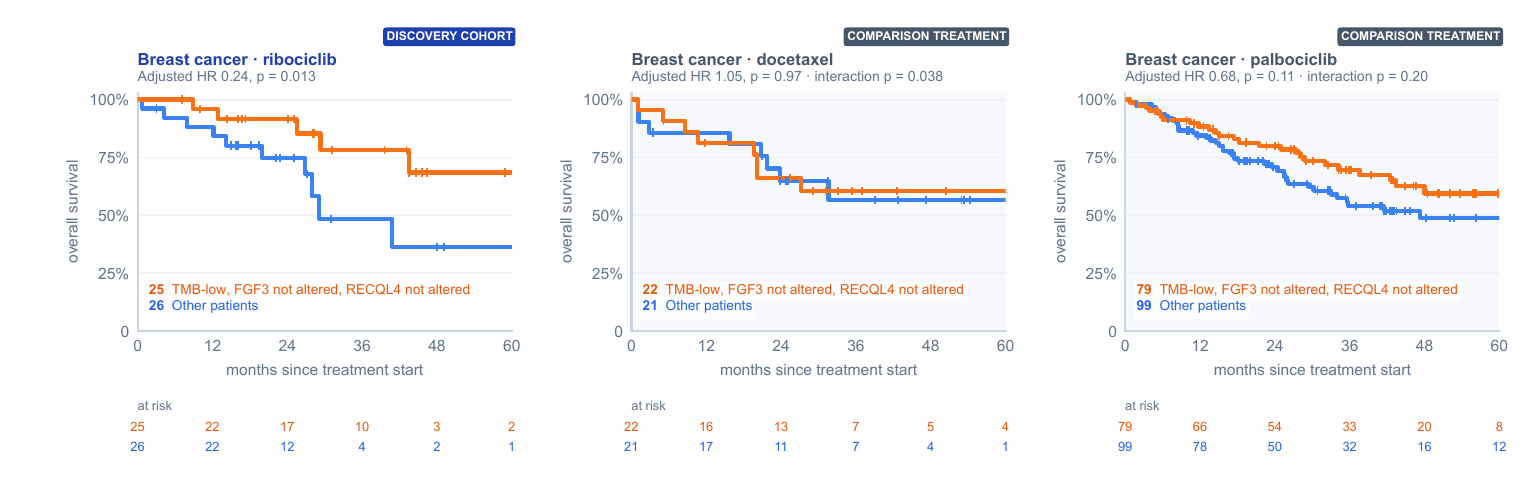}\\[4pt]
    \includegraphics[width=0.62\linewidth]{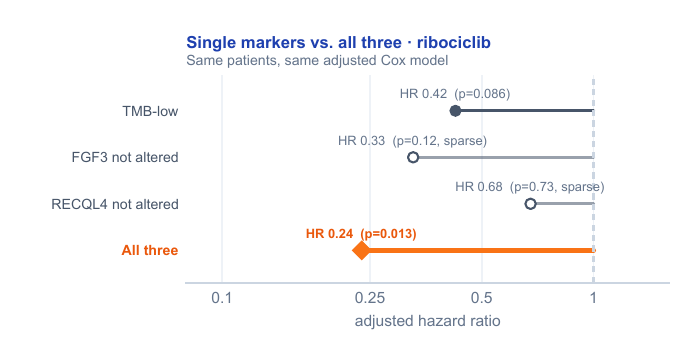}
    \caption{\textbf{Low TMB without \emph{FGF3} or \emph{RECQL4} alteration under ribociclib, docetaxel, and palbociclib in breast cancer.} \textbf{a}, Kaplan--Meier curves for patients in the TMB-low category without an \emph{FGF3} or \emph{RECQL4} alteration (orange) and all other profiled patients (blue) among patients treated with ribociclib (left), docetaxel (middle), and palbociclib (right). Grey panels tagged \emph{comparison treatment} apply the same rule to patients on a comparison treatment; the candidate was identified in the panel tagged \emph{discovery cohort}. \textbf{b}, Adjusted HRs for each marker alone and for all three, estimated on the same ribociclib-treated patients. Open markers denote estimates from groups with fewer than 10 patients or 3 deaths, which do not count as hits.}
    \label{fig:cs-ribociclib}
\end{figure}

\paragraph{Candidate 2: Low tumour mutational burden without \emph{FGF3} or \emph{RECQL4} alteration is associated with longer survival on ribociclib but not on docetaxel.} \ourmethod discovered a previously unreported three-biomarker subgroup associated with substantially longer survival on the CDK4/6 inhibitor ribociclib, but not on docetaxel chemotherapy, despite none of the individual biomarkers showing a significant association on its own.
Ribociclib is a CDK4/6 inhibitor used with endocrine therapy in hormone receptor-positive breast cancer. \emph{FGF3} lies on the 11q13 amplicon together with \emph{CCND1}, which encodes cyclin D1, the partner of CDK4/6, and \emph{RECQL4} encodes a RecQ helicase involved in DNA replication and repair. In the ribociclib-treated breast cancer cohort, \ourmethod proposed a rule combining the TMB-low category with the absence of \emph{FGF3} and \emph{RECQL4} alterations. Among the 51 patients, the 25 who met the rule had significantly longer overall survival than the remaining 26 (adjusted HR 0.24, $p = 0.013$; Figure~\ref{fig:cs-ribociclib}a), with a two-year survival of 91\% versus 75\% and a median overall survival not reached versus 29.1 months. The association did not extend to chemotherapy: among patients treated with docetaxel, the prespecified comparison treatment, the same subgroup showed no association with survival (HR 1.05), giving an HR ratio of 0.24 (interaction $p = 0.038$; $p = 0.041$ after excluding the two patients who appear in both cohorts). Under palbociclib, another CDK4/6 inhibitor, the subgroup HR pointed in the same direction but was weaker (0.68; interaction $p = 0.20$). No single marker was significant on its own (Figure~\ref{fig:cs-ribociclib}b): TMB-low status had an HR of 0.42 ($p = 0.086$), the \emph{FGF3} and \emph{RECQL4} estimates rest on only seven and five patients with an alteration, and \emph{RECQL4} status showed no association (HR 0.68, $p = 0.73$).

\textit{Closest prior work:} In paired biopsies from 60 patients with oestrogen receptor-positive metastatic breast cancer that had become resistant to endocrine therapy, FGFR pathway alterations, including \emph{FGF3} amplification, were found in 24 (40\%) of the resistant tumours and conferred cross-resistance to the CDK4/6 inhibitor palbociclib in vitro \citep{mao2020acquired}. Candidate 2 is consistent with this mechanism and, unlike that study, links it to overall survival on ribociclib in a cohort of similar size (51 patients). We also found no report that combines \emph{FGF3} status with tumour mutational burden and \emph{RECQL4} to identify patients with longer survival on ribociclib.

\begin{figure}[H]
    \centering
    \includegraphics[width=\linewidth]{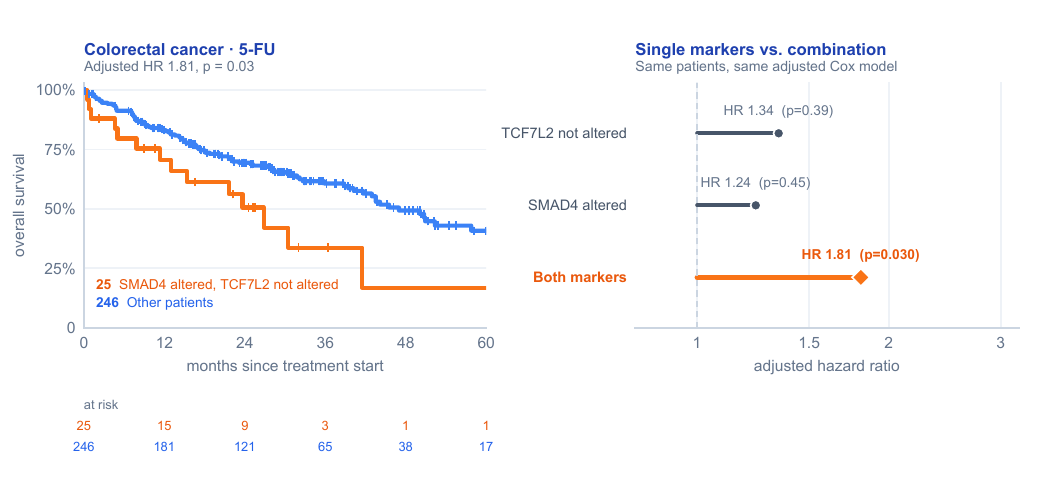}
    \caption{\textbf{\emph{SMAD4} and \emph{TCF7L2} in 5-FU-treated colorectal cancer.} Left: Kaplan--Meier curves for patients whose tumours carry a \emph{SMAD4} alteration without a \emph{TCF7L2} alteration (orange) and all other profiled patients (blue). Right: neither condition alone is associated with survival, whereas their combination is.}
    \label{fig:cs-smad4}
\end{figure}

\paragraph{Candidate 3: \emph{SMAD4} alteration is associated with poor survival in colorectal cancer only in the absence of \emph{TCF7L2} alteration.} \ourmethod discovered a previously unreported molecular subgroup in colorectal cancer by combining two biomarkers that individually showed no significant association with survival.
SMAD4 is the central transcriptional mediator of TGF-$\beta$ signalling, and TCF7L2 (also known as TCF4) is the transcription factor through which Wnt/$\beta$-catenin signalling regulates its target genes. In the 5-FU-treated colorectal cancer cohort, \ourmethod proposed a rule that combined a \emph{SMAD4} alteration with the absence of a \emph{TCF7L2} alteration. Neither condition was associated with survival on its own (\emph{SMAD4} altered: HR 1.24, $p = 0.45$; \emph{TCF7L2} not altered: HR 1.34, $p = 0.39$). In combination, however, they identified 25 patients with significantly shorter overall survival than the remaining 246 patients (adjusted HR 1.81, $p = 0.030$; Figure~\ref{fig:cs-smad4}), with a two-year survival of 51\% versus 69\% and a median overall survival of 26.8 versus 47.0 months. This conditional association would not be detected by single-marker screening, and it suggests that the prognostic impact of disrupted TGF-$\beta$ signalling depends on the integrity of the downstream Wnt transcriptional machinery.

\textit{Closest prior work:} Although \emph{SMAD4} and \emph{TCF7L2} are established components of cancer-associated signalling pathways, their combined prognostic significance remains poorly characterized. We found no prior report that the association between \emph{SMAD4} alteration and survival depends on \emph{TCF7L2} alteration status, in 5-FU-treated colorectal cancer or otherwise.

\begin{figure}[H]
    \centering
    \includegraphics[width=\linewidth]{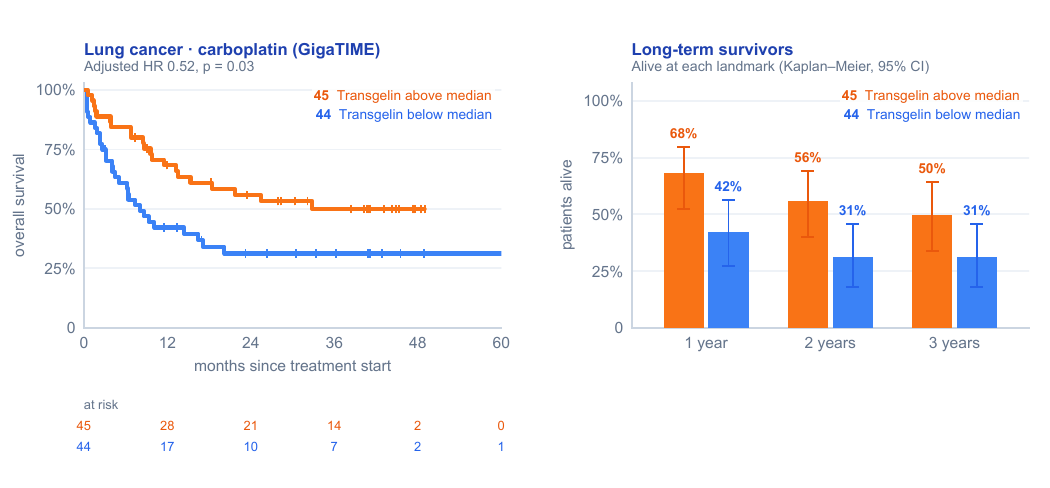}
    \caption{\textbf{H\&E-derived virtual transgelin and overall survival in carboplatin-treated lung cancer.} \textbf{a}, Kaplan--Meier curves for patients with GigaTIME virtual transgelin above (orange, $n = 45$) and below (blue, $n = 44$) the cohort median. \textbf{b}, Patients alive at one, two, and three years.}
    \label{fig:cs-transgelin}
\end{figure}

\paragraph{Candidate 4: H\&E-derived virtual transgelin is associated with favourable survival in carboplatin-treated lung cancer.}
\ourmethod discovered a previously unreported survival association using a protein biomarker that was never directly measured, but instead inferred from routine H\&E pathology slides. GigaTIME generates virtual multiplex immunofluorescence for 20 protein markers from H\&E images \citep{valanarasu2026multimodal}, enabling the study of tumour-microenvironment features in patients without dedicated multiplex assays. Transgelin (TAGLN, also known as SM22$\alpha$) is an actin-binding protein expressed by smooth-muscle cells and activated fibroblasts. Among 89 carboplatin-treated lung cancer patients with an H\&E slide, \ourmethod proposed a rule based solely on virtual transgelin activation with a threshold at the cohort median. Patients with above-median transgelin had significantly longer overall survival than those below the median (adjusted HR 0.52, $p = 0.034$; Figure~\ref{fig:cs-transgelin}a), with a median overall survival of 32.8 versus 8.0 months. Half of the patients with above-median transgelin were alive at three years compared with 31\% of the others (Figure~\ref{fig:cs-transgelin}b).

\textit{Closest prior work:} In a tissue microarray of 94 lung tumours, higher stromal transgelin measured by immunohistochemistry was associated with increased lymphatic metastasis, and fibroblast transgelin promoted tumour spread in mice \citep{sun2023transgelin}. These findings suggest a tumour-promoting role for stromal transgelin, contrasting with the favourable survival association discovered by \ourmethod. Notably, the prior study found no association between stromal transgelin and overall survival and did not examine treatment-specific outcomes. Candidate 4 instead identifies a strong survival association in a carboplatin-treated cohort of comparable size (89 patients) using transgelin inferred entirely from routine H\&E slides rather than directly measured protein expression.

\begin{figure}[H]
    \centering
    \includegraphics[width=\linewidth]{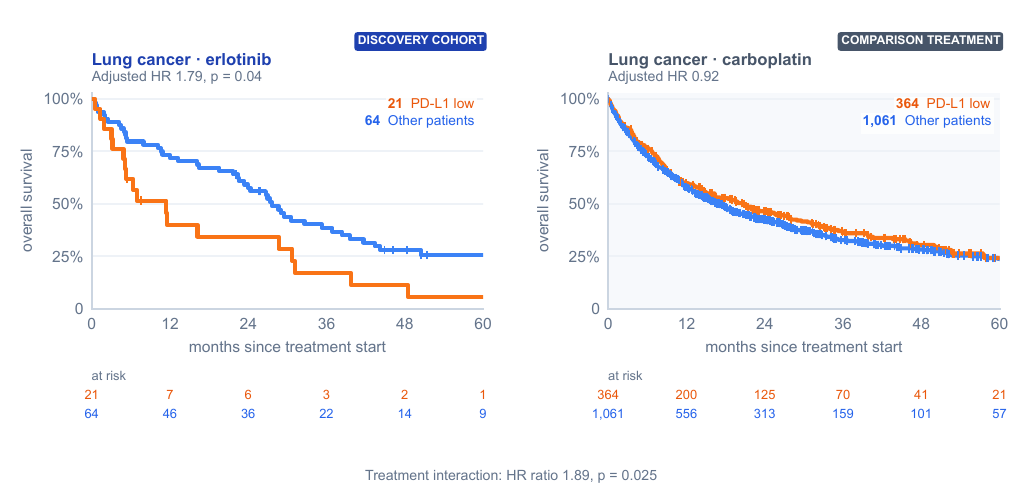}
    \caption{\textbf{PD-L1-low status under erlotinib and carboplatin in lung cancer.} Kaplan--Meier curves for the PD-L1-low subgroup (orange) and all other patients (blue) among patients treated with erlotinib (left) and carboplatin (right). Grey panels tagged \emph{comparison treatment} apply the same rule to patients on a comparison treatment; the candidate was identified in the panel tagged \emph{discovery cohort}.}
    \label{fig:cs-pdl1-erlotinib}
\end{figure}

\paragraph{Candidate 5: PD-L1-low status is associated with poor survival on erlotinib but not on carboplatin.}
Although PD-L1 is primarily used to guide immunotherapy, \ourmethod discovered that its expression status may also distinguish survival outcomes across non-immunotherapy treatments. Specifically, PD-L1-low status was associated with substantially worse survival in lung cancer patients receiving the EGFR tyrosine kinase inhibitor erlotinib, but not in those receiving carboplatin. Erlotinib is an EGFR tyrosine kinase inhibitor (TKI).  In the erlotinib-treated lung cancer cohort, \ourmethod identified PD-L1-low status as an adverse marker: the 21 patients in this category had a 12-month survival of 40\% versus 72\% for the remaining 64 patients and a median overall survival of 11.4 versus 27.6 months (adjusted HR 1.79, $p = 0.042$). To assess treatment specificity, we evaluated the same rule in carboplatin-treated lung cancer patients, in whom it showed no association with survival (364 versus 1,061 patients). In a joint model with a treatment-by-subgroup interaction, the subgroup HR was 1.74 under erlotinib and 0.92 under carboplatin (HR ratio 1.89, interaction $p = 0.025$; Figure~\ref{fig:cs-pdl1-erlotinib}). The adverse association is therefore specific to TKI therapy rather than a general prognostic effect of PD-L1 status.

\textit{Closest prior work:} PD-L1 is an established predictive biomarker for immune checkpoint inhibitors, but its relationship with EGFR-targeted therapies remains less clear. Candidate 5 identifies a distinct pattern: PD-L1-low status was associated with poor overall survival on erlotinib, while the same subgroup showed no significant survival association among carboplatin-treated patients. We found no prior report of this treatment-specific association.

\begin{figure}[H]
    \centering
    \includegraphics[width=\linewidth]{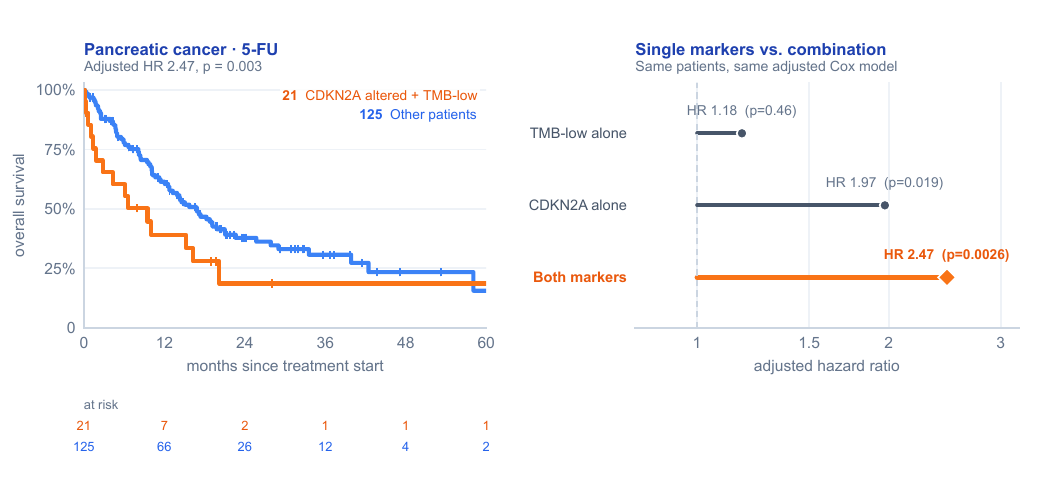}
    \caption{\textbf{Combined \emph{CDKN2A} alteration and low TMB in 5-FU-treated pancreatic cancer.} Left: Kaplan--Meier curves for patients whose tumours carry a \emph{CDKN2A} alteration and fall in the TMB-low category (orange) and all other profiled patients (blue). Right: adjusted HRs for each marker alone and for their combination, estimated on the same patients.}
    \label{fig:cs-cdkn2a}
\end{figure}

\paragraph{Candidate 6: Combined \emph{CDKN2A} alteration and low tumour mutational burden identify pancreatic cancer patients with poor survival.} Although \emph{CDKN2A} is an established driver and prognostic marker in pancreatic cancer, \ourmethod discovered that combining its alteration status with low tumour mutational burden (TMB) identifies a more sharply defined subgroup with poor survival. \emph{CDKN2A}, which encodes the cell-cycle inhibitor p16 is one of the four principal driver genes of pancreatic ductal adenocarcinoma, together with \emph{KRAS}, \emph{TP53}, and \emph{SMAD4}. In the 5-FU-treated pancreatic cancer cohort, \ourmethod first proposed \emph{CDKN2A} alteration as a single marker on its third attempt (HR 1.97, $p = 0.019$; 26 patients). Over the following 13 attempts, it evaluated PD-L1 and MSI categories, HLA alleles, \emph{SMAD4}, and marker pairs such as \emph{KRAS} with \emph{TP53}. On its seventeenth attempt, it returned to \emph{CDKN2A} with a refined rule that restricted the subgroup to tumours in the TMB-low category. The resulting subgroup of 21 patients had substantially shorter overall survival than the remaining 125 patients (adjusted HR 2.47, $p = 0.003$; Figure~\ref{fig:cs-cdkn2a}), with a median overall survival of 9.5 versus 16.8 months and a two-year survival of 19\% versus 38\%. TMB-low status alone was not associated with survival (HR 1.18, $p = 0.46$); the combination therefore isolates a higher-risk subset of \emph{CDKN2A}-altered tumours rather than reflecting two independent prognostic markers.

\textit{Closest prior work:} \emph{CDKN2A} already has prognostic evidence in pancreatic cancer: after surgical resection, loss of CDKN2A protein expression was associated with shorter disease-free and overall survival \citep{qian2018association}. Candidate 6 goes further in two ways: it establishes the association in 5-FU-treated patients, and it isolates a sharper high-risk subgroup, \emph{CDKN2A}-altered tumours in the TMB-low category, whose association with survival is both stronger and more significant than that of \emph{CDKN2A} alteration alone in the same patients (HR 2.47, $p = 0.003$, versus HR 1.97, $p = 0.019$). To our knowledge, this specific combination has not previously been reported as a prognostic marker in pancreatic cancer, highlighting how \ourmethod can refine established biomarkers into novel, clinically interpretable patient subgroups.

\subsection{Candidates from Out-of-Distribution Held-Out Cohorts}

To assess whether \ourmethod generalizes beyond the cohorts seen during reinforcement learning, we show some sample candidate biomarkers from the 14 out-of-distribution held-out cohorts that \ourmethod never saw during RL.

\begin{figure}[H]
    \centering
    \includegraphics[width=0.6\linewidth]{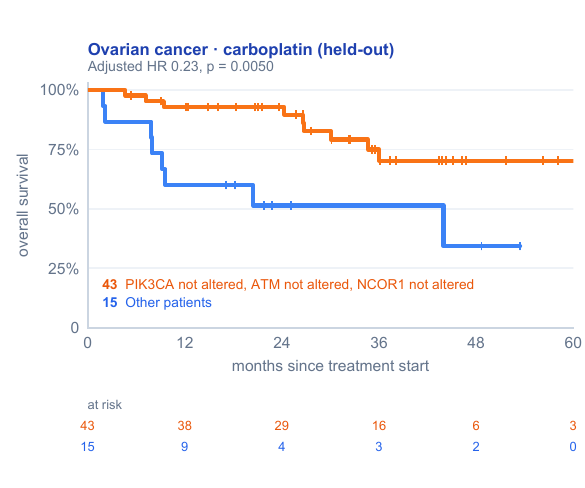}
    \caption{\textbf{Absence of \emph{PIK3CA}, \emph{ATM}, and \emph{NCOR1} alterations in carboplatin-treated ovarian cancer (held-out).} Kaplan--Meier curves for held-out patients without an alteration in any of the three genes (orange, $n = 43$) and all other profiled held-out patients (blue, $n = 15$).}
    \label{fig:cs-ovary}
\end{figure}

\paragraph{Candidate 7: Absence of \emph{PIK3CA}, \emph{ATM}, and \emph{NCOR1} alterations is associated with longer survival in carboplatin-treated ovarian cancer.}
\ourmethod discovered a previously unreported three-gene signature associated with markedly longer survival in carboplatin-treated ovarian cancer patients, despite each individual alteration being too rare for reliable standalone analysis. Carboplatin is the backbone of first-line chemotherapy for ovarian cancer. \emph{PIK3CA} encodes the catalytic subunit of PI3K, \emph{ATM} the kinase that initiates the response to DNA double-strand breaks, and \emph{NCOR1} a transcriptional corepressor.  Among the 58 held-out patients, the 43 without an alteration in any of them had significantly longer overall survival than the 15 with at least one (adjusted HR 0.23, $p = 0.005$; Figure~\ref{fig:cs-ovary}) with a two-year survival of 93\% versus 51\% and a median overall survival not reached versus 44.0 months. None of the three markers could be tested on its own because only four to seven of these patients carried each alteration, fewer than the minimum of 10 patients per group; the association is defined by the combination.

\textit{Closest prior work:} In 85 platinum-treated patients with high-grade serous ovarian cancer, homologous-recombination deficiency was associated with platinum sensitivity and longer progression-free survival, and \emph{NCOR1} copy-number loss was enriched in tumours with this deficiency \citep{wen2022homologous}. This indirect link would predict longer survival with an \emph{NCOR1} alteration, the opposite direction to Candidate 7; however, that study reported only this enrichment and did not relate \emph{NCOR1} itself to survival. Candidate 7 instead identifies a previously unreported three-gene signature spanning PI3K signalling, DNA damage response, and transcriptional regulation, whose joint absence is associated with substantially longer overall survival on carboplatin. We found no prior report combining \emph{PIK3CA}, \emph{ATM}, and \emph{NCOR1} status to stratify outcomes under platinum chemotherapy, highlighting how \ourmethod can discover clinically interpretable multigene associations that are inaccessible to individual-marker analyses.

\begin{figure}[H]
    \centering
    \includegraphics[width=\linewidth]{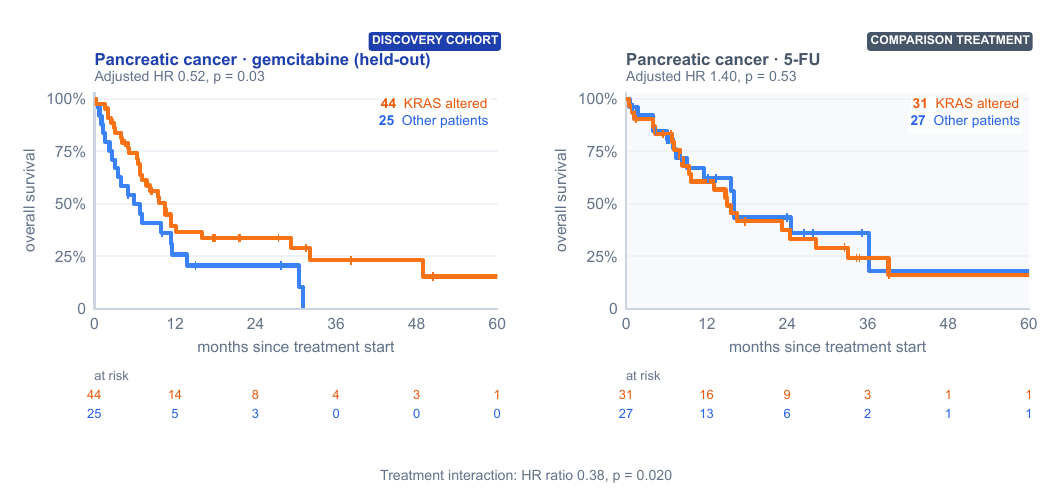}\\[4pt]
    \includegraphics[width=0.5\linewidth]{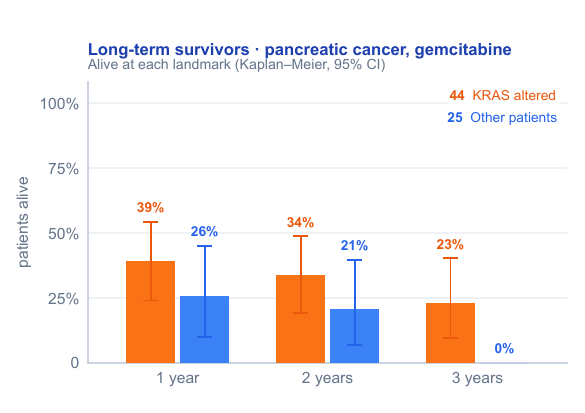}
    \caption{\textbf{\emph{KRAS} alteration under gemcitabine and 5-FU in pancreatic cancer.} \textbf{a}, Kaplan--Meier curves for patients with a \emph{KRAS} alteration (orange) and patients without a \emph{KRAS} alteration (blue) among held-out patients treated with gemcitabine (left) and patients treated with 5-FU (right). Grey panels tagged \emph{comparison treatment} apply the same rule to patients on a comparison treatment; the candidate was identified in the panel tagged \emph{discovery cohort}. \textbf{b}, Held-out gemcitabine-treated patients alive at one, two, and three years.}
    \label{fig:cs-kras}
\end{figure}

\paragraph{Candidate 8: \emph{KRAS} alteration is associated with longer survival on gemcitabine but not on 5-FU.}
\emph{KRAS} is altered in more than 90\% of pancreatic cancers, and first-line treatment is typically based on either a gemcitabine-containing or a fluoropyrimidine-containing regimen. In held-out patients, \ourmethod found that \emph{KRAS}-altered patients had significantly longer overall survival on gemcitabine than patients without a \emph{KRAS} alteration (44 versus 25 patients; adjusted HR 0.52, $p = 0.031$; Figure~\ref{fig:cs-kras}a), with a median overall survival of 10.4 versus 5.9 months. Among \emph{KRAS}-altered patients, 34\% were alive at two years and 23\% at three years, whereas the Kaplan--Meier estimate for the remaining patients reached zero at 31 months (Figure~\ref{fig:cs-kras}b).  It was also specific to gemcitabine: among 5-FU-treated pancreatic cancer patients, the same subgroup showed a trend toward shorter survival (HR 1.40), yielding an HR ratio of 0.38 (interaction $p = 0.020$).

\textit{Closest prior work:} In a nationwide clinicogenomic database of 2,433 patients with metastatic pancreatic adenocarcinoma, \emph{KRAS} G12D and G12V variants were associated with worse outcomes than wild-type \emph{KRAS}, and FOLFIRINOX with better outcomes than gemcitabine-based therapy \citep{norton2025kras}. That analysis compared specific variants with wild-type tumours across chemotherapy regimens, whereas Candidate 8 isolates gemcitabine-treated patients, is defined by any \emph{KRAS} alteration, and differs significantly from the same rule under 5-FU in the same health system. We found no report of longer survival with a \emph{KRAS} alteration specifically under gemcitabine.

\flushbottom
\section{Discussion and Limitations}
\label{sec:discussion}

\paragraph{Discovery budget.}
\ourmethod was evaluated under a constrained compute budget: discovery was capped at 50 attempts per cohort and the reasoning length of each attempt was limited by the available hardware.  GPT-6.2 Astra, in contrast was evaluated at the maximum reasoning effort available through its API. Our comparisons may therefore understate what \ourmethod can achieve. Longer sequential discovery and larger reasoning budgets enabled by more powerful inference hardware  could further improve its discovery performance.

\paragraph{Interpretation of discovered associations.} Supported hypotheses identify patient subgroups with differential survival in observational data but these associations should not be interpreted as causal effects yet. Although we use covariate-adjusted Cox models that account for demographic factors and ECOG performance status, residual confounding may persist due to  incomplete clinical information and other prognostic factors. Some hypotheses cannot be reliably evaluated because only a small number of patients have the clinical or molecular information needed to define the relevant subgroup, limiting statistical power and the ability to draw robust conclusions. Addressing these limitations requires richer longitudinal clinical and treatment data, larger cohorts, and causal inference approaches such as target-trial emulation \citep{hernan2016using}.

\paragraph{Generalization.} In test-time discovery setting, the same patients provide the training reward, guide the search, and score the hypotheses, thus the resulting hazard ratios and $p$-values may be optimistic. Nevertheless, the improvements observed on held-out cohorts and the replication of individual associations in an independent dataset from an external healthcare system (MSK-CHORD) provide encouraging evidence of generalizability. Further evaluation across diverse healthcare systems, pharmaceutical clinical trial cohorts, and patient populations outside the United States will be important to establish the broader applicability of \ourmethod.

\section{Conclusion}

We introduce \ourmethod, an LLM-based biomedical discovery engine post-trained through reinforcement learning on population-scale real-world clinical data. At its core, \ourmethod leverages survival analyses of observed patient outcomes into a verifiable reward signal, enabling LLMs to learn to identify clinically interpretable patient subgroups with statistically supported differences in survival without human annotations or an LLM-based judge. Reinforcement learning, together with our training harness, nearly triples the number of statistically supported associations discovered by the same open 27B-parameter model, while the learned discovery capability generalizes to cancer type–drug pairs never encountered during training. Crucially, since  \ourmethod leverages open-weight LLMs, the entire framework can be deployed within a health system's own infrastructure, allowing sensitive patient data to remain within the institution. Finally, our work points toward a new paradigm for biomedical discovery: by transforming real-world clinical data into a verifiable environment, AI systems can learn directly from the collective clinical experience of patient populations, using observed patient outcomes as an adaptive reward to uncover previously unrecognized associations among biomarkers, treatments, and clinical outcomes.

\bibliography{iclr2026_conference}
\bibliographystyle{iclr2026_conference}

\clearpage

\appendix

\section{Dataset Description}
\label{app:dataset}

\paragraph{Data source.} The data come from the electronic health records of the Providence health system, comprising 51 hospitals and more than 1,000 clinics across seven U.S. states, and were analyzed retrospectively under institutional review board approval (Section~\ref{sec:cohorts}). For each patient, the records combine structured and LLM-structured clinical data (diagnoses, cancer stage, treatments and their dates, laboratory values, ECOG performance status, smoking status, and vital status), tumor sequencing results (gene alterations, tumor mutational burden, and microsatellite status), immunohistochemistry (PD-L1), HLA alleles recorded with the molecular data, and H\&E whole-slide images, from which GigaTIME infers virtual multiplex immunofluorescence for 20 protein markers.

\paragraph{Inclusion criteria.} Each cohort is defined by a primary tumor site and a drug. Treatment episodes were assigned to the most recent preceding or same-day recorded cancer diagnosis, and patients entered the corresponding cancer type--treatment cohort. The outcome is overall survival from the start of treatment to death, with patients alive at last contact censored. Patients were split at the patient level, with a fixed random seed, into a training partition and a held-out test partition, so that no patient appears in both. For evaluation, each patient contributes the earliest treatment record in a cohort.

\paragraph{Feature alignment and covariates.} Molecular biomarkers were linked to treatment initiation using the nearest available dated biomarker profile within an inclusive $\pm 6$-month window. ECOG and dated smoking assessments were linked using the most recent assessment within 6 months before or on treatment initiation. A feature is eligible in a cohort if it is not a routine laboratory value, is observed in at least 30 training-partition patients, and takes finite, nonconstant values. The analyses adjusted for age at treatment initiation, sex, ECOG, smoking, and CNS metastasis.

\paragraph{Cohorts.} We constructed 51 cancer type--treatment cohorts: 37 used for reinforcement learning and 14 held out, covering 8 cancer types and 29 drugs (Table~\ref{tab:all-cohorts}). The number of features depends on the data available in each cohort and ranges from 585 to 934. Of the reinforcement learning cohorts, 31 are evaluated in test-time discovery and 6 had no eligible non-laboratory feature and were not evaluated. Because a patient treated with several drugs appears in several cohorts, the per-cohort patient counts sum to 70,845, from 36,542 unique patients.

{\small
\renewcommand{\arraystretch}{1.08}
\begin{longtable}{@{}l l c r@{}}
\caption{\textbf{All cancer type--treatment cohorts.} Set: RL, used for reinforcement learning and evaluated in test-time discovery; RL$^{*}$, used for reinforcement learning but not evaluated because no non-laboratory feature met the eligibility criteria; held-out, never used during training. Patients: unique patients in the cohort.}
\label{tab:all-cohorts}\\
\toprule
Drug & Drug class & Set & Patients \\
\midrule
\endfirsthead
\multicolumn{4}{@{}l}{\textit{Table~\ref{tab:all-cohorts} continued}} \\
\toprule
Drug & Drug class & Set & Patients \\
\midrule
\endhead
\bottomrule
\endfoot
\rowcolor{tablegroup}\multicolumn{4}{@{}l}{\textcolor{bxnavy}{\textbf{Bladder cancer}} \textcolor{bxslate}{(5 RL, 1 held-out)}} \\
Carboplatin & Platinum chemotherapy & RL & 381 \\
Gemcitabine & Antimetabolite & RL & 1,099 \\
Pembrolizumab & PD-1 inhibitor & RL & 398 \\
Fluorouracil & Antimetabolite & RL$^{*}$ & 295 \\
Methotrexate & Antimetabolite & RL$^{*}$ & 194 \\
Cisplatin & Platinum chemotherapy & Held-out & 792 \\
\rowcolor{tablegroup}\multicolumn{4}{@{}l}{\textcolor{bxnavy}{\textbf{Breast cancer}} \textcolor{bxslate}{(8 RL, 2 held-out)}} \\
Abemaciclib & CDK4/6 inhibitor & RL & 807 \\
Docetaxel & Taxane & RL & 4,198 \\
Doxorubicin & Anthracycline & RL & 4,653 \\
Nab-paclitaxel & Taxane & RL & 429 \\
Paclitaxel & Taxane & RL & 6,096 \\
Pertuzumab & HER2 antibody & RL & 1,796 \\
Ribociclib & CDK4/6 inhibitor & RL & 390 \\
Trastuzumab Deruxtecan & HER2 antibody--drug conjugate & RL & 335 \\
Palbociclib & CDK4/6 inhibitor & Held-out & 1,919 \\
Trastuzumab & HER2 antibody & Held-out & 4,916 \\
\rowcolor{tablegroup}\multicolumn{4}{@{}l}{\textcolor{bxnavy}{\textbf{Colorectal cancer}} \textcolor{bxslate}{(6 RL, 2 held-out)}} \\
Capecitabine & Antimetabolite & RL & 1,428 \\
Cetuximab & EGFR antibody & RL & 334 \\
Fluorouracil & Antimetabolite & RL & 1,631 \\
Irinotecan & Topoisomerase I inhibitor & RL & 981 \\
Carboplatin & Platinum chemotherapy & RL$^{*}$ & 171 \\
Panitumumab & EGFR antibody & RL$^{*}$ & 208 \\
Bevacizumab & VEGF antibody & Held-out & 1,849 \\
Oxaliplatin & Platinum chemotherapy & Held-out & 2,775 \\
\rowcolor{tablegroup}\multicolumn{4}{@{}l}{\textcolor{bxnavy}{\textbf{Esophageal cancer}} \textcolor{bxslate}{(0 RL, 1 held-out)}} \\
Carboplatin & Platinum chemotherapy & Held-out & 810 \\
\rowcolor{tablegroup}\multicolumn{4}{@{}l}{\textcolor{bxnavy}{\textbf{Kidney cancer}} \textcolor{bxslate}{(2 RL, 1 held-out)}} \\
Pembrolizumab & PD-1 inhibitor & RL & 264 \\
Ipilimumab & CTLA-4 inhibitor & RL$^{*}$ & 157 \\
Nivolumab & PD-1 inhibitor & Held-out & 526 \\
\rowcolor{tablegroup}\multicolumn{4}{@{}l}{\textcolor{bxnavy}{\textbf{Lung cancer}} \textcolor{bxslate}{(10 RL, 5 held-out)}} \\
Carboplatin & Platinum chemotherapy & RL & 5,405 \\
Cisplatin & Platinum chemotherapy & RL & 1,770 \\
Docetaxel & Taxane & RL & 622 \\
Durvalumab & PD-L1 inhibitor & RL & 644 \\
Erlotinib & EGFR kinase inhibitor & RL & 554 \\
Fluorouracil & Antimetabolite & RL & 262 \\
Gemcitabine & Antimetabolite & RL & 733 \\
Nab-paclitaxel & Taxane & RL & 162 \\
Paclitaxel & Taxane & RL & 2,576 \\
Methotrexate & Antimetabolite & RL$^{*}$ & 439 \\
Atezolizumab & PD-L1 inhibitor & Held-out & 634 \\
Nivolumab & PD-1 inhibitor & Held-out & 1,033 \\
Osimertinib & EGFR kinase inhibitor & Held-out & 901 \\
Pembrolizumab & PD-1 inhibitor & Held-out & 2,618 \\
Pemetrexed & Antimetabolite & Held-out & 3,039 \\
\rowcolor{tablegroup}\multicolumn{4}{@{}l}{\textcolor{bxnavy}{\textbf{Ovarian cancer}} \textcolor{bxslate}{(0 RL, 1 held-out)}} \\
Carboplatin & Platinum chemotherapy & Held-out & 2,414 \\
\rowcolor{tablegroup}\multicolumn{4}{@{}l}{\textcolor{bxnavy}{\textbf{Pancreatic cancer}} \textcolor{bxslate}{(6 RL, 1 held-out)}} \\
Capecitabine & Antimetabolite & RL & 495 \\
Fluorouracil & Antimetabolite & RL & 885 \\
Irinotecan & Topoisomerase I inhibitor & RL & 1,038 \\
Nab-paclitaxel & Taxane & RL & 906 \\
Oxaliplatin & Platinum chemotherapy & RL & 1,084 \\
Paclitaxel & Taxane & RL & 847 \\
Gemcitabine & Antimetabolite & Held-out & 1,952 \\
\midrule
\multicolumn{3}{@{}l}{\textbf{Total} (51 cohorts, 29 drugs)} & 70,845 \\
\end{longtable}
}

\section{Evaluation Cohorts and Patient Splits}
\label{app:eval-protocol}
\label{app:cohorts}

The patients of every cohort were split at the patient level, with a fixed random seed, into a training partition and a held-out test partition, so that no patient appears in both. Reinforcement learning used only the training partitions of the training cohorts; the held-out cohorts and all held-out test patients were never used during training. For evaluation, each patient contributes a single treatment record per cohort, the earliest one, selected without using outcomes. A feature is eligible in a cohort if it is not a routine laboratory value, is observed in at least 30 training-partition patients, and takes finite, nonconstant values. Tables~\ref{tab:train-cohorts} and~\ref{tab:test-cohorts} list the evaluated cohorts.

\paragraph{Test-time discovery cohorts.} Table~\ref{tab:train-cohorts} lists the 31 cohorts evaluated in test-time discovery, grouped by cancer type. In this setting, both the tools and the scoring use the training patients of each cohort, that is, the patients on which \ourmethod 27B was trained. Six further training cohorts (bladder 5-FU, bladder methotrexate, colon carboplatin, colon panitumumab, kidney ipilimumab, lung methotrexate) had no eligible non-laboratory feature and were not evaluated.

\paragraph{Held-out cohorts.} Table~\ref{tab:test-cohorts} lists the 14 held-out cohorts. Within each, the training partition serves as the \emph{proposal set}: during the search, the tools report subgroup sizes, hazard ratios, and $p$-values computed on these patients only. Every hypothesis is then scored once on the held-out test patients, whose outcomes the model never sees. A fifteenth planned cohort (breast trastuzumab emtansine) had no eligible non-laboratory feature and was excluded.

\paragraph{Comparison treatments.} Predictive hits compare each cohort's treatment with up to two comparison treatments for the same cancer and with the same non-treatment eligibility, chosen by treatment class and then alphabetically, without using outcomes. The esophagus and ovary carboplatin cohorts have no such comparison, so they can yield prognostic but not predictive hits.

\begin{table}[H]
\centering
\scriptsize
\caption{Test-time discovery cohorts, grouped by cancer type. Patients and deaths: unique patients in each cohort. Features: eligible molecular, HLA, and vTIME features, with the number of vTIME features in parentheses. Comparison treatments are used for predictive hits.}
\label{tab:train-cohorts}
\renewcommand{\arraystretch}{1.1}
\begin{tabularx}{\linewidth}{@{}llrrr>{\raggedright\arraybackslash}X@{}}
\toprule
Treatment & Drug class & Patients & Deaths & Features & Comparison treatments \\
\midrule
\rowcolor{tablegroup}\multicolumn{6}{@{}l}{\textcolor{bxnavy}{\textbf{Bladder cancer}} \textcolor{bxslate}{(3 cohorts)}} \\
Carboplatin & Platinum chemotherapy & 381 & 248 & 295 & Fluorouracil, Gemcitabine \\
Gemcitabine & Antimetabolite & 1,099 & 427 & 435 & Fluorouracil, Methotrexate \\
Pembrolizumab & PD-1 inhibitor & 398 & 212 & 332 & Carboplatin, Fluorouracil \\
\rowcolor{tablegroup}\multicolumn{6}{@{}l}{\textcolor{bxnavy}{\textbf{Breast cancer}} \textcolor{bxslate}{(8 cohorts)}} \\
Abemaciclib & CDK4/6 inhibitor & 807 & 183 & 268 & Ribociclib, Docetaxel \\
Docetaxel & Taxane & 4,198 & 586 & 264 & Nab-paclitaxel, Paclitaxel \\
Doxorubicin & Anthracycline & 4,653 & 896 & 350 & Abemaciclib, Docetaxel \\
Nab-paclitaxel & Taxane & 429 & 229 & 186 & Docetaxel, Paclitaxel \\
Paclitaxel & Taxane & 6,096 & 1,417 & 491 & Docetaxel, Nab-paclitaxel \\
Pertuzumab & HER2 antibody & 1,796 & 266 & 288 & Trastuzumab Deruxtecan, Abemaciclib \\
Ribociclib & CDK4/6 inhibitor & 390 & 111 & 298 & Abemaciclib, Docetaxel \\
Trastuzumab Deruxtecan & HER2 antibody--drug conjugate & 335 & 152 & 179 & Pertuzumab, Abemaciclib \\
\rowcolor{tablegroup}\multicolumn{6}{@{}l}{\textcolor{bxnavy}{\textbf{Colorectal cancer}} \textcolor{bxslate}{(4 cohorts)}} \\
Capecitabine & Antimetabolite & 1,428 & 510 & 474 & Fluorouracil, Carboplatin \\
Cetuximab & EGFR antibody & 334 & 213 & 172 & Panitumumab, Capecitabine \\
Fluorouracil (5-FU) & Antimetabolite & 1,631 & 677 & 581 & Capecitabine, Carboplatin \\
Irinotecan & Topoisomerase I inhibitor & 981 & 579 & 423 & Capecitabine, Carboplatin \\
\rowcolor{tablegroup}\multicolumn{6}{@{}l}{\textcolor{bxnavy}{\textbf{Kidney cancer}} \textcolor{bxslate}{(1 cohort)}} \\
Pembrolizumab & PD-1 inhibitor & 264 & 104 & 251 & Ipilimumab \\
\rowcolor{tablegroup}\multicolumn{6}{@{}l}{\textcolor{bxnavy}{\textbf{Lung cancer}} \textcolor{bxslate}{(9 cohorts)}} \\
Carboplatin & Platinum chemotherapy & 5,405 & 3,739 & 659 (20) & Cisplatin, Docetaxel \\
Cisplatin & Platinum chemotherapy & 1,770 & 984 & 447 & Carboplatin, Docetaxel \\
Docetaxel & Taxane & 622 & 474 & 234 & Nab-paclitaxel, Paclitaxel \\
Durvalumab & PD-L1 inhibitor & 644 & 291 & 438 & Carboplatin, Cisplatin \\
Erlotinib & EGFR kinase inhibitor & 554 & 449 & 38 & Carboplatin, Cisplatin \\
Fluorouracil (5-FU) & Antimetabolite & 262 & 151 & 120 & Gemcitabine, Methotrexate \\
Gemcitabine & Antimetabolite & 733 & 540 & 320 & Fluorouracil, Methotrexate \\
Nab-paclitaxel & Taxane & 162 & 125 & 64 & Docetaxel, Paclitaxel \\
Paclitaxel & Taxane & 2,576 & 1,790 & 563 (20) & Docetaxel, Nab-paclitaxel \\
\rowcolor{tablegroup}\multicolumn{6}{@{}l}{\textcolor{bxnavy}{\textbf{Pancreatic cancer}} \textcolor{bxslate}{(6 cohorts)}} \\
Capecitabine & Antimetabolite & 495 & 328 & 214 & Fluorouracil, Irinotecan \\
Fluorouracil (5-FU) & Antimetabolite & 885 & 614 & 409 & Capecitabine, Irinotecan \\
Irinotecan & Topoisomerase I inhibitor & 1,038 & 713 & 406 & Capecitabine, Fluorouracil \\
Nab-paclitaxel & Taxane & 906 & 711 & 471 (20) & Paclitaxel, Capecitabine \\
Oxaliplatin & Platinum chemotherapy & 1,084 & 756 & 430 & Capecitabine, Fluorouracil \\
Paclitaxel & Taxane & 847 & 672 & 423 & Nab-paclitaxel, Capecitabine \\
\midrule
\multicolumn{2}{@{}l}{\textbf{Total} (31 cohorts)} & 43,203 & 19,147 & & \\
\bottomrule
\end{tabularx}
\end{table}

\begin{table}[H]
\centering
\scriptsize
\caption{Held-out cohorts, grouped by cancer type. Patients, deaths, features, and comparison treatments as in Table~\ref{tab:train-cohorts}.}
\label{tab:test-cohorts}
\renewcommand{\arraystretch}{1.1}
\begin{tabularx}{\linewidth}{@{}llrrr>{\raggedright\arraybackslash}X@{}}
\toprule
Treatment & Drug class & Patients & Deaths & Features & Comparison treatments \\
\midrule
\rowcolor{tablegroup}\multicolumn{6}{@{}l}{\textcolor{bxnavy}{\textbf{Bladder cancer}} \textcolor{bxslate}{(1 cohort)}} \\
Cisplatin & Platinum chemotherapy & 792 & 389 & 348 & Carboplatin, Fluorouracil \\
\rowcolor{tablegroup}\multicolumn{6}{@{}l}{\textcolor{bxnavy}{\textbf{Breast cancer}} \textcolor{bxslate}{(2 cohorts)}} \\
Palbociclib & CDK4/6 inhibitor & 1,919 & 932 & 533 (20) & Abemaciclib, Ribociclib \\
Trastuzumab & HER2 antibody & 4,916 & 786 & 352 & Pertuzumab, Trastuzumab Deruxtecan \\
\rowcolor{tablegroup}\multicolumn{6}{@{}l}{\textcolor{bxnavy}{\textbf{Colorectal cancer}} \textcolor{bxslate}{(2 cohorts)}} \\
Bevacizumab & VEGF antibody & 1,849 & 1,032 & 594 (20) & Capecitabine, Carboplatin \\
Oxaliplatin & Platinum chemotherapy & 2,775 & 1,028 & 623 (20) & Carboplatin, Bevacizumab \\
\rowcolor{tablegroup}\multicolumn{6}{@{}l}{\textcolor{bxnavy}{\textbf{Esophageal cancer}} \textcolor{bxslate}{(1 cohort)}} \\
Carboplatin & Platinum chemotherapy & 810 & 481 & 396 & none \\
\rowcolor{tablegroup}\multicolumn{6}{@{}l}{\textcolor{bxnavy}{\textbf{Kidney cancer}} \textcolor{bxslate}{(1 cohort)}} \\
Nivolumab & PD-1 inhibitor & 526 & 293 & 279 & Ipilimumab, Pembrolizumab \\
\rowcolor{tablegroup}\multicolumn{6}{@{}l}{\textcolor{bxnavy}{\textbf{Lung cancer}} \textcolor{bxslate}{(5 cohorts)}} \\
Atezolizumab & PD-L1 inhibitor & 634 & 386 & 395 & Durvalumab, Carboplatin \\
Nivolumab & PD-1 inhibitor & 1,033 & 771 & 400 & Atezolizumab, Carboplatin \\
Osimertinib & EGFR kinase inhibitor & 901 & 467 & 372 & Erlotinib, Atezolizumab \\
Pembrolizumab & PD-1 inhibitor & 2,618 & 1,671 & 617 (20) & Atezolizumab, Carboplatin \\
Pemetrexed & Antimetabolite & 3,039 & 1,939 & 586 (20) & Fluorouracil, Gemcitabine \\
\rowcolor{tablegroup}\multicolumn{6}{@{}l}{\textcolor{bxnavy}{\textbf{Ovarian cancer}} \textcolor{bxslate}{(1 cohort)}} \\
Carboplatin & Platinum chemotherapy & 2,414 & 1,088 & 547 & none \\
\rowcolor{tablegroup}\multicolumn{6}{@{}l}{\textcolor{bxnavy}{\textbf{Pancreatic cancer}} \textcolor{bxslate}{(1 cohort)}} \\
Gemcitabine & Antimetabolite & 1,952 & 1,519 & 542 (20) & Capecitabine, Fluorouracil \\
\midrule
\multicolumn{2}{@{}l}{\textbf{Total} (14 cohorts)} & 26,178 & 12,782 & & \\
\bottomrule
\end{tabularx}
\end{table}

Patient counts are summed over cohorts; a patient treated with several drugs can appear in more than one cohort.

\newpage
\section{Feature Inventory}
\label{app:features}

\needspace{12\baselineskip}
{\small
\renewcommand{\arraystretch}{1.08}
\begin{longtable}{@{}l l l@{}}
\caption{\textbf{Complete GigaTIME feature inventory.}
GigaTIME features are continuous model-inferred tissue measurements.
Dilution factors, fluorophore names, and assay-channel suffixes are
removed from the displayed feature names for clarity.}
\label{tab:supp_gigatime_features}\\
\toprule
Marker & Type & Interpretation \\
\midrule
\endfirsthead
\multicolumn{3}{@{}l}{\textit{Table~\ref{tab:supp_gigatime_features} continued}} \\
\toprule
Marker & Type & Interpretation \\
\midrule
\endhead
\bottomrule
\endfoot
\rowcolor{tablegroup}\multicolumn{3}{@{}l}{\textcolor{bxnavy}{\textbf{Immune cell populations}} \textcolor{bxslate}{(11 markers)}} \\
CD3 & Continuous & T-cell-associated signal \\
CD4 & Continuous & Helper T-cell-associated signal \\
CD8 & Continuous & Cytotoxic T-cell-associated signal \\
T-bet & Continuous & Type-1 immune / T-cell differentiation signal \\
CD20 & Continuous & B-cell-associated signal \\
CD138 & Continuous & Plasma-cell / epithelial-associated signal \\
CD68 & Continuous & Macrophage / myeloid-associated signal \\
CD11c & Continuous & Dendritic / myeloid-associated signal \\
CD14 & Continuous & Monocyte / myeloid-associated signal \\
CD16 & Continuous & NK-cell / myeloid-associated signal \\
Tryptase & Continuous & Mast-cell-associated signal \\
\rowcolor{tablegroup}\multicolumn{3}{@{}l}{\textcolor{bxnavy}{\textbf{Immune checkpoints}} \textcolor{bxslate}{(2 markers)}} \\
PD-1 & Continuous & Immune-checkpoint-associated signal \\
PD-L1 & Continuous & Immune-checkpoint-ligand-associated signal \\
\rowcolor{tablegroup}\multicolumn{3}{@{}l}{\textcolor{bxnavy}{\textbf{Proliferation and apoptosis}} \textcolor{bxslate}{(3 markers)}} \\
Ki-67 & Continuous & Proliferation-associated signal \\
PHH3 & Continuous & Mitotic activity-associated signal \\
Caspase-3 & Continuous & Apoptosis-associated signal \\
\rowcolor{tablegroup}\multicolumn{3}{@{}l}{\textcolor{bxnavy}{\textbf{Epithelial, stromal and vascular compartments}} \textcolor{bxslate}{(4 markers)}} \\
Cytokeratin & Continuous & Epithelial / tumor-associated signal \\
Transgelin & Continuous & Stromal / smooth-muscle-associated signal \\
Actin & Continuous & Cytoskeletal / tissue-structure signal \\
CD34 & Continuous & Endothelial / progenitor-associated signal \\
\end{longtable}
}

\needspace{12\baselineskip}
{\small
\renewcommand{\arraystretch}{1.08}
\begin{longtable}{@{}l l l l@{}}
\caption{\textbf{Complete binary molecular feature inventory.}
Each feature represents the presence or absence of the corresponding
molecular alteration or molecular call.}
\label{tab:supp_molecular_features}\\
\toprule
Gene & Gene & Gene & Gene \\
\midrule
\endfirsthead
\multicolumn{4}{@{}l}{\textit{Table~\ref{tab:supp_molecular_features} continued}} \\
\toprule
Gene & Gene & Gene & Gene \\
\midrule
\endhead
\bottomrule
\endfoot
\rowcolor{tablegroup}\multicolumn{4}{@{}l}{\textcolor{bxnavy}{\textbf{Gene alterations}} \textcolor{bxslate}{(490 genes)}} \\
ABL1 & ABL2 & ABRAXAS1 & ACVR1 \\
ACVR1B & ADGRA2 & AKT1 & AKT2 \\
AKT3 & ALK & ALOX12B & AMER1 \\
ANKRD11 & ANKRD26 & APC & AR \\
ARAF & ARFRP1 & ARID1A & ARID1B \\
ARID2 & ARID4B & ARID5B & ASXL1 \\
ASXL2 & ATM & ATR & ATRX \\
AURKA & AURKB & AXIN1 & AXIN2 \\
AXL & B2M & BAP1 & BARD1 \\
BBC3 & BCL10 & BCL2 & BCL2L1 \\
BCL2L11 & BCL2L2 & BCL6 & BCOR \\
BCORL1 & BCR & BIRC3 & BLM \\
BMPR1A & BRAF & BRCA1 & BRCA2 \\
BRD4 & BRIP1 & BTG1 & BTK \\
CALR & CARD11 & CASP8 & CBL \\
CBFB & CCND1 & CCND2 & CCND3 \\
CCNE1 & CD274 & CD276 & CD74 \\
CD79A & CD79B & CDC73 & CDH1 \\
CDK4 & CDK6 & CDK8 & CDK12 \\
CDKN1A & CDKN1B & CDKN2A & CDKN2B \\
CDKN2C & CENPA & CHEK1 & CHEK2 \\
CIC & COP1 & CREBBP & CRKL \\
CRLF2 & CSF1R & CSF3R & CTLA4 \\
CTCF & CTNNA1 & CTNNB1 & CUX1 \\
CXCR4 & CYLD & DAXX & DDR2 \\
DDX41 & DICER1 & DIS3 & DNMT1 \\
DNMT3A & DNMT3B & DOT1L & E2F3 \\
EGFR & EGFR\_ALK & EIF1AX & EIF4A2 \\
EIF4E & EMSY & EP300 & EPCAM \\
EPHA3 & EPHA5 & EPHA7 & EPHB1 \\
ERBB2 & ERBB3 & ERBB4 & ERCC1 \\
ERCC2 & ERCC3 & ERCC4 & ERCC5 \\
ERG & ERRFI1 & ESR1 & ETS1 \\
ETV1 & ETV4 & ETV5 & ETV6 \\
EWSR1 & EZH2 & FANCA & FANCC \\
FANCD2 & FANCE & FANCF & FANCG \\
FANCI & FANCL & FAS & FAT1 \\
FBXW7 & FGF1 & FGF2 & FGF3 \\
FGF4 & FGF5 & FGF6 & FGF7 \\
FGF8 & FGF9 & FGF10 & FGF14 \\
FGF19 & FGF23 & FGFR1 & FGFR2 \\
FGFR3 & FGFR4 & FH & FLCN \\
FLI1 & FLT1 & FLT3 & FLT4 \\
FOXA1 & FOXL2 & FOXP1 & FRS2 \\
FUBP1 & FYN & GABRA6 & GATA1 \\
GATA2 & GATA3 & GATA4 & GATA6 \\
GEN1 & GID4 & GLI1 & GNA11 \\
GNA13 & GNAQ & GNAS & GPS2 \\
GRIN2A & GRM3 & GSK3B & HGF \\
HIF1A & HNF1A & HNRNPK & HOXB13 \\
HRAS & HSD3B1 & HSP90AA1 & ICOSLG \\
IDH1 & IDH2 & IFNGR1 & IGF1 \\
IGF1R & IGF2 & IKBKE & IKZF1 \\
IL10 & IL7R & INHA & INHBA \\
INPP4A & INPP4B & INSR & INSRR \\
IRF2 & IRF4 & IRS1 & IRS2 \\
JAK1 & JAK2 & JAK3 & JUN \\
KAT6A & KAT7 & KDM4C & KDM5A \\
KDM5C & KDM6A & KDR & KEAP1 \\
KEL & KIF5B & KIT & KLF4 \\
KLHL6 & KMT2A & KMT2B & KMT2C \\
KMT2D & KRAS & LAMP1 & LATS1 \\
LATS2 & LMO1 & LRP1B & LZTR1 \\
MAGI2 & MALT1 & MAP2K1 & MAP2K2 \\
MAP2K4 & MAP3K1 & MAP3K4 & MAP3K13 \\
MAP3K14 & MAPK1 & MAPK3 & MAX \\
MCL1 & MDC1 & MDM2 & MDM4 \\
MED12 & MEF2B & MEN1 & MET \\
MGA & MITF & MLH1 & MLLT3 \\
MPL & MRE11 & MSH2 & MSH3 \\
MSH6 & MST1 & MST1R & MTOR \\
MUTYH & MYB & MYC & MYCL \\
MYCL1 & MYCN & MYD88 & MYOD1 \\
NAB2 & NBN & NCOA3 & NCOR1 \\
NEGR1 & NF1 & NF2 & NFE2L2 \\
NFKBIA & NKX2-1 & NKX3-1 & NOTCH1 \\
NOTCH2 & NOTCH3 & NOTCH4 & NPM1 \\
NRAS & NRG1 & NSD1 & NSD3 \\
NTRK1 & NTRK2 & NTRK3 & NUP93 \\
NUP214 & NUTM1 & PAK1 & PAK3 \\
PAK5 & PALB2 & PARP1 & PAX3 \\
PAX5 & PAX7 & PAX8 & PBRM1 \\
PDCD1 & PDCD1LG2 & PDGFRA & PDGFRB \\
PDPK1 & PGR & PHF6 & PHOX2B \\
PIK3C2B & PIK3C2G & PIK3CA & PIK3CB \\
PIK3CD & PIK3CG & PIK3R1 & PIK3R2 \\
PIK3R3 & PIM1 & PLCG2 & PLK2 \\
PMS1 & PMS2 & PNRC1 & POLD1 \\
POLE & PPARG & PPM1D & PPP2R1A \\
PPP2R2A & PPP6C & PRDM1 & PREX2 \\
PRKCI & PRKDC & PRKN & PRSS8 \\
PTCH1 & PTEN & PTPN11 & PTPRD \\
PTPRK & PTPRS & PTPRT & QKI \\
RAC1 & RAD21 & RAD50 & RAD51 \\
RAD51B & RAD51C & RAD51D & RAD52 \\
RAD54L & RAF1 & RANBP2 & RARA \\
RASA1 & RB1 & RBM10 & RECQL4 \\
REL & RET & RHEB & RHOA \\
RICTOR & RIT1 & RNF43 & ROS1 \\
RPS6KA4 & RPS6KB1 & RPS6KB2 & RPTOR \\
RUNX1 & RUNX1T1 & RYBP & SDHA \\
SDHAF2 & SDHB & SDHC & SDHD \\
SETBP1 & SETD2 & SF3B1 & SH2B3 \\
SHQ1 & SLIT2 & SLX4 & SMAD2 \\
SMAD3 & SMAD4 & SMAD5 & SMARCA2 \\
SMARCA4 & SMARCB1 & SMARCD1 & SMC1A \\
SMC3 & SMO & SNCAIP & SOCS1 \\
SOX2 & SOX9 & SOX10 & SOX17 \\
SPEN & SPOPL & SPTA1 & SRC \\
SRSF2 & STAG1 & STAG2 & STAT3 \\
STAT4 & STAT5A & STAT5B & STK11 \\
STK40 & SUFU & SUZ12 & SYK \\
TAF1 & TBX3 & TCF3 & TCF7L2 \\
TENT5C & TERC & TERT & TET1 \\
TET2 & TFE3 & TFRC & TGFBR1 \\
TGFBR2 & TMEM127 & TMPRSS2 & TNFAIP3 \\
TNFRSF14 & TOP1 & TOP2A & TP53 \\
TP63 & TRAF2 & TRAF7 & TSC1 \\
TSC2 & TSHR & U2AF1 & VEGFA \\
VHL & VTCN1 & WT1 & XIAP \\
XPO1 & XRCC2 & YAP1 & YES1 \\
ZBTB2 & ZBTB7A & ZFHX3 & ZNF217 \\
ZNF703 & ZRSR2 &  &  \\
\end{longtable}
}

\needspace{12\baselineskip}
{\small
\renewcommand{\arraystretch}{1.08}
\begin{longtable}{@{}l l l@{}}
\caption{\textbf{Complete clinical feature inventory available to \ourmethod.}
Continuous variables summarize routinely collected patient measurements at or near treatment initiation, while binary variables indicate the presence or absence of the corresponding clinical characteristic.}
\label{tab:supp_clinical_features}\\
\toprule
Feature & Type & Description \\
\midrule
\endfirsthead
\multicolumn{3}{@{}l}{\textit{Table~\ref{tab:supp_clinical_features} continued}} \\
\toprule
Feature & Type & Description \\
\midrule
\endhead
\bottomrule
\endfoot
\rowcolor{tablegroup}\multicolumn{3}{@{}l}{\textcolor{bxnavy}{\textbf{Continuous clinical measurements}} \textcolor{bxslate}{(12 features)}} \\
Age at treatment start & Continuous & Patient age at treatment initiation \\
Albumin & Continuous & Serum albumin concentration \\
Alkaline phosphatase (ALP) & Continuous & Serum alkaline phosphatase \\
Alanine aminotransferase (ALT) & Continuous & Serum alanine aminotransferase \\
Aspartate aminotransferase (AST) & Continuous & Serum aspartate aminotransferase \\
Bilirubin & Continuous & Serum bilirubin concentration \\
ECOG performance status & Continuous & Eastern Cooperative Oncology Group performance status \\
Hemoglobin & Continuous & Blood hemoglobin concentration \\
Lymphocytes & Continuous & Peripheral-blood lymphocyte count \\
Neutrophils & Continuous & Peripheral-blood neutrophil count \\
Platelets & Continuous & Peripheral-blood platelet count \\
White blood cells & Continuous & Peripheral-blood white blood cell count \\
\rowcolor{tablegroup}\multicolumn{3}{@{}l}{\textcolor{bxnavy}{\textbf{Binary clinical characteristics}} \textcolor{bxslate}{(6 features)}} \\
CNS metastasis present & Binary & Presence of central nervous system metastasis \\
CNS metastasis absent & Binary & Absence of central nervous system metastasis \\
Smoking status: smoker & Binary & Recorded positive smoking status \\
Smoking status: non-smoker & Binary & Recorded negative smoking status \\
Sex: male & Binary & Recorded male sex \\
Sex: female & Binary & Recorded female sex \\
\rowcolor{tablegroup}\multicolumn{3}{@{}l}{\textcolor{bxnavy}{\textbf{Clinically reported biomarker categories}} \textcolor{bxslate}{(7 features)}} \\
PD-L1 high & Binary & Clinically reported high PD-L1 expression category \\
PD-L1 low & Binary & Clinically reported low PD-L1 expression category \\
PD-L1 negative & Binary & Clinically reported PD-L1-negative category \\
TMB high & Binary & Tumor mutational burden categorized as high \\
TMB low & Binary & Tumor mutational burden categorized as low \\
MSI high & Binary & Microsatellite instability categorized as high \\
MSI low & Binary & Microsatellite instability categorized as low \\
\end{longtable}
}

\needspace{12\baselineskip}
{\small
\renewcommand{\arraystretch}{1.08}
\begin{longtable}{@{}l l l l@{}}
\caption{\textbf{HLA feature inventory.} HLA class I alleles that entered the feature catalogue of at least one evaluated cohort.  Gene-level flags and unresolved HLA calls in the source data are not listed.}
\label{tab:supp_hla_features}\\
\toprule
HLA allele & HLA allele & HLA allele & HLA allele \\
\midrule
\endfirsthead
\multicolumn{4}{@{}l}{\textit{Table~\ref{tab:supp_hla_features} continued}} \\
\toprule
HLA allele & HLA allele & HLA allele & HLA allele \\
\midrule
\endhead
\bottomrule
\endfoot
\rowcolor{tablegroup}\multicolumn{4}{@{}l}{\textcolor{bxnavy}{\textbf{HLA-A}} \textcolor{bxslate}{(58 alleles)}} \\
HLA-A*01:01 & HLA-A*01:02 & HLA-A*01:37 & HLA-A*02:01 \\
HLA-A*02:02 & HLA-A*02:03 & HLA-A*02:04 & HLA-A*02:05 \\
HLA-A*02:06 & HLA-A*02:07 & HLA-A*02:09 & HLA-A*02:11 \\
HLA-A*02:17 & HLA-A*02:19 & HLA-A*02:21 & HLA-A*02:77 \\
HLA-A*02:233 & HLA-A*03:01 & HLA-A*03:02 & HLA-A*03:12 \\
HLA-A*11:01 & HLA-A*11:02 & HLA-A*23:01 & HLA-A*23:17 \\
HLA-A*24:02 & HLA-A*24:03 & HLA-A*24:07 & HLA-A*24:09N \\
HLA-A*24:26 & HLA-A*25:01 & HLA-A*26:01 & HLA-A*26:03 \\
HLA-A*26:08 & HLA-A*29:01 & HLA-A*29:02 & HLA-A*29:10 \\
HLA-A*30:01 & HLA-A*30:02 & HLA-A*30:04 & HLA-A*31:01 \\
HLA-A*31:02 & HLA-A*32:01 & HLA-A*32:44 & HLA-A*33:01 \\
HLA-A*33:03 & HLA-A*33:05 & HLA-A*34:01 & HLA-A*34:02 \\
HLA-A*36:01 & HLA-A*66:01 & HLA-A*68:01 & HLA-A*68:02 \\
HLA-A*68:03 & HLA-A*69:01 & HLA-A*74:01 & HLA-A*74:02 \\
HLA-A*74:03 & HLA-A*80:01 &  &  \\
\rowcolor{tablegroup}\multicolumn{4}{@{}l}{\textcolor{bxnavy}{\textbf{HLA-B}} \textcolor{bxslate}{(122 alleles)}} \\
HLA-B*07:02 & HLA-B*07:04 & HLA-B*07:05 & HLA-B*07:06 \\
HLA-B*08:01 & HLA-B*08:09 & HLA-B*13:01 & HLA-B*13:02 \\
HLA-B*14:01 & HLA-B*14:02 & HLA-B*14:61 & HLA-B*15:01 \\
HLA-B*15:02 & HLA-B*15:03 & HLA-B*15:04 & HLA-B*15:06 \\
HLA-B*15:07 & HLA-B*15:09 & HLA-B*15:10 & HLA-B*15:15 \\
HLA-B*15:17 & HLA-B*15:18 & HLA-B*15:20 & HLA-B*15:21 \\
HLA-B*15:24 & HLA-B*15:25 & HLA-B*15:35 & HLA-B*15:37 \\
HLA-B*15:39 & HLA-B*15:220 & HLA-B*15:228 & HLA-B*18:01 \\
HLA-B*18:02 & HLA-B*18:03 & HLA-B*27:02 & HLA-B*27:04 \\
HLA-B*27:05 & HLA-B*27:06 & HLA-B*27:07 & HLA-B*27:09 \\
HLA-B*27:14 & HLA-B*27:45 & HLA-B*35:01 & HLA-B*35:02 \\
HLA-B*35:03 & HLA-B*35:05 & HLA-B*35:08 & HLA-B*35:12 \\
HLA-B*35:14 & HLA-B*35:16 & HLA-B*35:17 & HLA-B*35:43 \\
HLA-B*35:51 & HLA-B*35:208 & HLA-B*37:01 & HLA-B*38:01 \\
HLA-B*38:02 & HLA-B*38:05 & HLA-B*38:09 & HLA-B*39:01 \\
HLA-B*39:05 & HLA-B*39:06 & HLA-B*39:08 & HLA-B*39:13 \\
HLA-B*40:01 & HLA-B*40:02 & HLA-B*40:05 & HLA-B*40:06 \\
HLA-B*40:08 & HLA-B*40:10 & HLA-B*40:11 & HLA-B*40:14 \\
HLA-B*41:01 & HLA-B*41:02 & HLA-B*42:01 & HLA-B*44:02 \\
HLA-B*44:03 & HLA-B*44:04 & HLA-B*44:05 & HLA-B*44:06 \\
HLA-B*44:09 & HLA-B*44:27 & HLA-B*44:46 & HLA-B*44:55 \\
HLA-B*44:204 & HLA-B*45:01 & HLA-B*46:01 & HLA-B*46:18 \\
HLA-B*47:01 & HLA-B*48:01 & HLA-B*48:03 & HLA-B*49:01 \\
HLA-B*50:01 & HLA-B*50:02 & HLA-B*51:01 & HLA-B*51:02 \\
HLA-B*51:07 & HLA-B*51:09 & HLA-B*51:30 & HLA-B*51:42 \\
HLA-B*52:01 & HLA-B*52:05 & HLA-B*53:01 & HLA-B*54:01 \\
HLA-B*55:01 & HLA-B*55:02 & HLA-B*56:01 & HLA-B*56:02 \\
HLA-B*56:03 & HLA-B*57:01 & HLA-B*57:02 & HLA-B*57:03 \\
HLA-B*57:79N & HLA-B*58:01 & HLA-B*58:02 & HLA-B*58:11 \\
HLA-B*59:01 & HLA-B*78:01 & HLA-B*78:02 & HLA-B*81:01 \\
HLA-B*81:02 & HLA-B*83:01 &  &  \\
\rowcolor{tablegroup}\multicolumn{4}{@{}l}{\textcolor{bxnavy}{\textbf{HLA-C}} \textcolor{bxslate}{(49 alleles)}} \\
HLA-C*01:02 & HLA-C*01:03 & HLA-C*02:02 & HLA-C*02:10 \\
HLA-C*03:02 & HLA-C*03:03 & HLA-C*03:04 & HLA-C*03:05 \\
HLA-C*03:126 & HLA-C*04:01 & HLA-C*04:03 & HLA-C*04:04 \\
HLA-C*04:82 & HLA-C*05:01 & HLA-C*05:53 & HLA-C*06:02 \\
HLA-C*07:01 & HLA-C*07:02 & HLA-C*07:04 & HLA-C*07:06 \\
HLA-C*07:14 & HLA-C*07:18 & HLA-C*07:19 & HLA-C*07:27 \\
HLA-C*07:36 & HLA-C*07:419 & HLA-C*08:01 & HLA-C*08:02 \\
HLA-C*08:03 & HLA-C*08:04 & HLA-C*08:27 & HLA-C*08:94 \\
HLA-C*12:02 & HLA-C*12:03 & HLA-C*12:04 & HLA-C*12:24 \\
HLA-C*14:02 & HLA-C*14:03 & HLA-C*14:06 & HLA-C*15:02 \\
HLA-C*15:04 & HLA-C*15:05 & HLA-C*16:01 & HLA-C*16:02 \\
HLA-C*16:04 & HLA-C*17:01 & HLA-C*17:03 & HLA-C*18:01 \\
HLA-C*18:02 &  &  &  \\
\end{longtable}
}

\section{External Validation}
\label{app:external_val}

Patients were matched to the cancer type and named treatment specified by each hypothesis. Treatments, just like Providence, were assigned to the most recent preceding or same-day tumor registry cancer diagnosis. Since overall survival in MSK-CHORD is anchored to the first sequenced specimen, we selected the earliest recorded treatment start strictly after that specimen date within each patient cancer type–treatment context. We recalculated survival from treatment initiation by subtracting the interval between the first specimen and the selected treatment start. Patients whose recorded death or last follow-up occurred on or before the selected treatment start were excluded.

Molecular biomarkers and ECOG were selected similarly as Providence. Any recorded mutation counted as present regardless of pathogenicity annotation, while absence required panel coverage without a recorded mutation. Untested genes remained missing. Binary PD-L1 assessments were linked separately using the nearest dated assessment within the same window. Mutation levels, such as MSI-low, PD-L1 high, were not available in MSK-CHORD.

We filtered the hypotheses for the four cancer types represented in MSK-CHORD (breast, colorectal, non-small-cell lung, and pancreatic cancers).
To harmonize covariate adjustment, we replaced the original Providence five covariate specification (age, sex, ECOG, smoking, and CNS metastasis) with sex, ECOG, smoking, and CNS metastasis in both datasets. Patients without the complete set of covariates were dropped.

{\small
\renewcommand{\arraystretch}{1.08}
\begin{longtable}{@{}p{0.26\linewidth} p{0.49\linewidth}@{}}
\caption{\textbf{MSK-CHORD feature availability.} Availability of the distinct feature tokens used in the hypotheses usable in at least one cohort.}
\label{tab:msk_feature_overlap}\\
\toprule
Availability & Feature names \\
\midrule
\endfirsthead
\multicolumn{2}{@{}l}{\textit{Table~\ref{tab:msk_feature_overlap} continued}} \\
\toprule
Availability & Feature names \\
\midrule
\endhead
\bottomrule
\endfoot
\rowcolor{tablegroup}\multicolumn{2}{@{}l}{\textcolor{bxnavy}{\textbf{Observable}}} \\
Usable in at least one MSK-CHORD cancer type–treatment cohort
& APC, CDKN2A, ERCC3, ESR1, FAT1, FBXW7, FGF4, KMT2C, KMT2D, KRAS, MGA, NF1, NOTCH3, PTEN, RB1, RECQL4, RET, SMAD4, SMARCA4, SPEN, TCF7L2, TET1, TP53, ZFHX3; EGFR OR ALK mutation composite; PD-L1-negative \\
\rowcolor{tablegroup}\multicolumn{2}{@{}l}{\textcolor{bxnavy}{\textbf{Not reconstructable or available}}} \\
Mutation status unknown
& KAT6A, LRP1B, PRKDC, SPTA1 \\
HLA class I alleles unavailable
& HLA-A*02:01, HLA-A*24:02, HLA-B*08:01, HLA-B*35:01, HLA-C*04:01, HLA-C*05:01, HLA-C*06:02, HLA-C*07:01, HLA-C*07:02 \\
vTIME protein-markers unavailable
& GT-CD34, GT-Tryptase \\
Biomarker categories not reconstructable
& MSI-low, PD-L1-high, PD-L1-low, TMB-high, TMB-low \\
\end{longtable}
}

\begin{figure}[t]
    \centering
    \includegraphics[width=\linewidth,height=0.72\textheight,keepaspectratio]{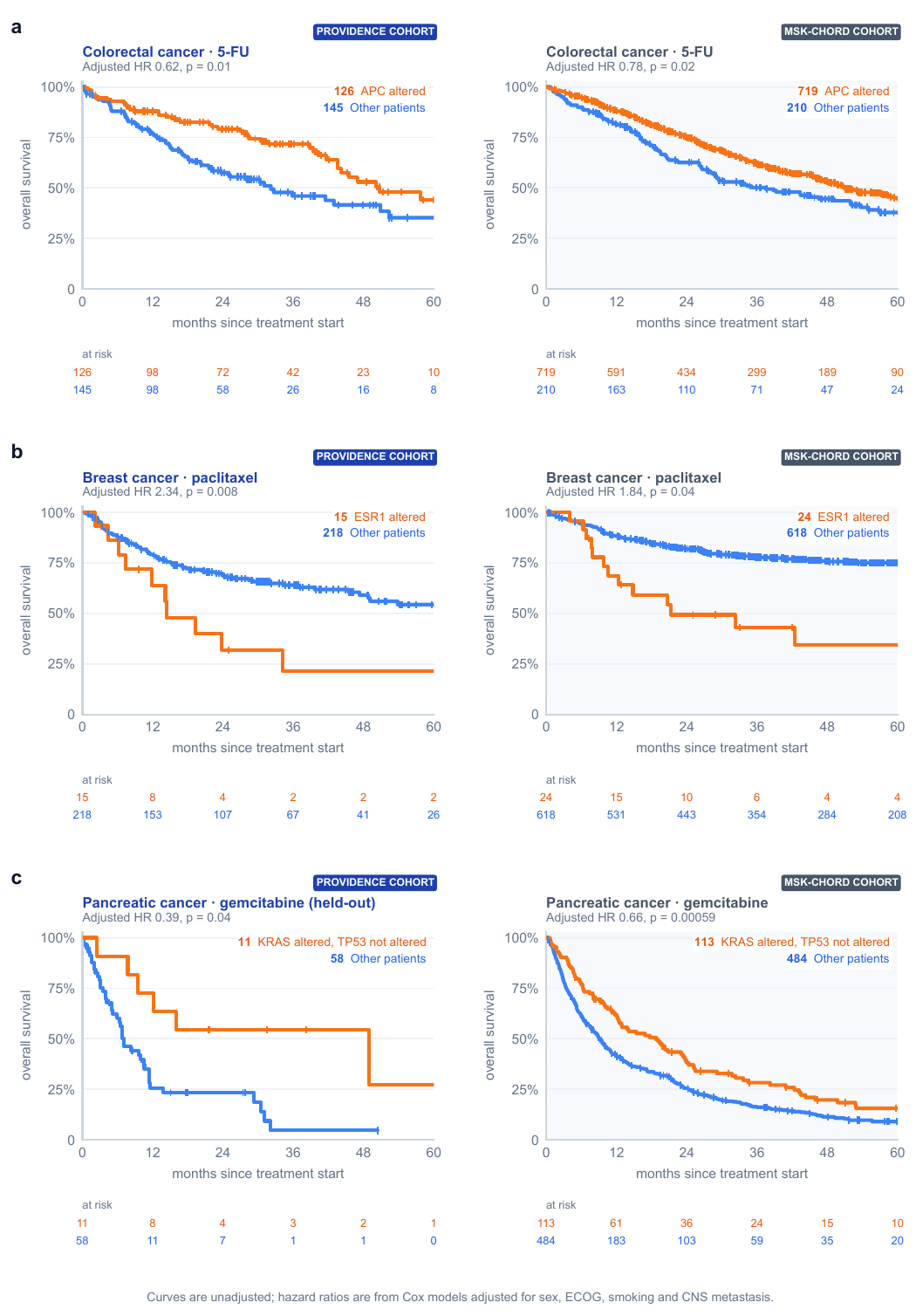}
    \caption{\textbf{Directionally concordant survival associations in Providence and MSK-CHORD.} Each row compares Providence (left) with MSK-CHORD (right): (a) APC mutation in colorectal cancer treated with 5-FU; (b) ESR1 mutation in breast cancer treated with paclitaxel; (c) KRAS mutation without TP53 mutation in pancreatic cancer treated with gemcitabine (held-out cohort). Orange denotes patients satisfying the row's hypothesis and blue denotes other patients.}
    \label{fig:msk_case_study}
\end{figure}

\end{document}